%% file: main.tex
\pdfoutput=1
\def\ERBarxiv{1}
\documentclass[11pt]{article}

\IfFileExists{acl.sty}{%
  \ifdefined\ERBarxiv\usepackage[final]{acl}\else\usepackage[review]{acl}\fi
}{%
  \usepackage[a4paper,margin=2.5cm]{geometry}
  \usepackage[numbers]{natbib}
}
\usepackage{booktabs}
\usepackage{tabularx}
\usepackage{microtype}
\usepackage{multirow}
\usepackage{times}
\usepackage[T1]{fontenc}
\usepackage{latexsym}
\usepackage{amsmath}
\usepackage{amssymb}
\usepackage{graphicx}
\usepackage{adjustbox}
\usepackage{tikz}
\usetikzlibrary{arrows.meta,positioning,fit,calc}
\definecolor{erexp}{HTML}{1F3864}
\definecolor{erstate}{HTML}{147A73}
\definecolor{ergold}{HTML}{C8641A}
\definecolor{ercase}{HTML}{5FA8A0}
\usepackage{xcolor}
\usepackage{url}
\usepackage{placeins}

\usepackage{hyperref}

\newcommand{\erb}{\textsc{ExperienceReaderBench}}
\newcommand{\taubench}{$\tau$-bench}

\input{v19_numbers}

\input{v19_validity_numbers}

\title{\erb: Diagnosing Whether Language Models\\ Can Apply Supplied Experience}

\ifdefined\ERBarxiv
\author{Heng Lu$^{1}$\thanks{Corresponding author: \texttt{luheng@microsoft.com}.} \quad Gang Liu$^{1}$ \quad Hengtao Wu$^{2}$\thanks{Work done during an internship at Microsoft.} \quad Yuxuan Hu$^{1}$ \quad Guoli Ye$^{1}$ \quad Bo Ren$^{1}$ \\
\textbf{Xie Chen$^{2}$ \quad Jian Xue$^{1}$ \quad Huaming Wang$^{1}$ \quad Jinyu Li$^{1}$} \\
$^{1}$Microsoft, Redmond, WA, USA \quad $^{2}$Shanghai Jiao Tong University, Shanghai, China}
\else
\author{Anonymous ACL submission}
\fi

\begin{document}
\raggedbottom
\maketitle

\begin{abstract}
Language agents are expected to adapt to local procedures by reusing recorded
experience instead of being retrained.  When such an agent errs,
end-to-end scores cannot tell whether it lacked the right experience or failed to
use it.  We study the second case: given relevant experience, does a model take
the action it implies?  Experience often records cases rather than rules, so the
model must infer the rule and judge whether it applies.  \erb{} (ERB)
contains 384 pairs of situations from 128 fictional teams that differ in one
detail, such as who sent a request, and need different actions under a local
rule; without memory, no run solves more than \MaxNonePair\% of pairs.  Giving the
same rules as cases, explicit rules, principles or summaries to \NumModels{}
models, we find that following a rule does not imply inferring it:
GPT-5.2 solves \FormGptRuleReason\% of pairs given the rule but \FormGptRel\% given
the cases (\GptHiRelPair\% at its highest reasoning effort), and models that
follow rules equally well differ by up to \IfStrongFactsSpread{} points with facts
and principles.  With the relevant cases selected the best models solve over
90\%, but none exceeds \SolvTeamPrinciplesBestAll\% with team-wide principles or
\SolvTeamSummaryBestAll\% with a team summary, and labeling a rule as verified
policy rather than experience changes accuracy by up to \FrameMaxDiff{} points.
\end{abstract}

\section{Introduction}

\input{fig_task}

Language agents are now deployed for many customers, each with its own tools and
procedures that the model never saw in training; two teams may handle the
same request differently.  Retraining a model for every customer
does not scale, so agents are instead given memory: records of their own or other
agents' past work, such as reflections, trajectories or distilled lessons, that
are retrieved and reused at inference time
\citep{shinn2023reflexion,zhao2023expel,ouyang2025reasoningbank,yu2026sim}.
These systems are evaluated end to end.  When an agent with memory takes the wrong
action, the score does not say why: the right experience may never have been
stored or retrieved, or it may have been in front of the model, which then failed
to act on it.  Memory benchmarks measure the first part, whether information is
kept and found \citep{maharana2024locomo,wu2024longmemeval,hu2025memoryagentbench},
and agent benchmarks measure the whole system
\citep{liu2024agentbench,qin2024toolbench,yao2024taubench}.  The second part is
rarely measured on its own, yet if a model cannot apply what it retrieves, the
effort spent writing and retrieving memory does not pay off.

That second part is not always trivial.  A memory entry that states a rule
(``if a colleague relays the request, check with the traveler first'') can simply be followed.  But experience is
often recorded as what happened in past cases, with the rule behind it left
implicit.  Like a new teammate reading a predecessor's notes, the model must
then infer the rule, judge whether the current situation is one it covers, and
choose the action.  We call this step
\emph{experience reading}: given relevant experience, choosing the next action
it implies.

Figure~\ref{fig:task} shows an example.  A trip record holds two drafted routes
from the airport to a hotel, and a message asks the agent to save the rail-first
one.  One past note says that a save request relayed by an internal colleague is
not the traveler's approval of that version; another shows that when the traveler
had not settled on a version, the agent asked the traveler to pick one before
saving.  Neither note alone says what to do, but together they imply that the
agent should save the plan when the traveler sends the message and check with the
traveler when a colleague relays it.

\erb{} (ERB) measures experience reading directly.  It supplies the relevant
experience, so retrieval cannot fail, and scores only the model's next action, so
no environment or tool execution is needed.  Each item is a pair of situations,
like the two save requests, that differ in one detail and need different
actions.  The pair prevents shortcuts: a model that ignores the detail, or always
takes the cautious action, can get one situation right but never the pair.  The
teams' rules are local, so general knowledge cannot supply them; without memory,
no run solves more than \MaxNonePair\% of pairs.

To see which part of experience reading is hard, we give the same rules in four
forms: past \emph{cases}, an explicit \emph{rule}, \emph{facts and principles}
that must be connected, and a team \emph{summary}, covering either the rule being
tested (\emph{Local}) or all of a team's rules (\emph{Team}).  Our contributions are:
\begin{itemize}
  \item \textbf{A clean test of experience use}: 384 counterfactual pairs from 128
  teams in eight domains, whose two states differ in one or two lines and need
  different actions (\S\ref{sec:example}).  Without the experience no run solves
  more than \MaxNonePair\% of pairs, so the score reflects reading the memory,
  not prior knowledge.
  \item \textbf{A diagnostic, not just a leaderboard}: to our knowledge, ERB is
  the first benchmark that keeps an agent's decision fixed and varies only the
  form of the supplied experience (past cases, explicit rules, principles or
  summaries), so that inferring a rule can be measured separately from following
  it.  This shows which models read experience well and which memory form a
  system should store.  Across
  \NumModels{} models, following a rule does not imply inferring it (models
  that follow rules about equally well differ by up to \IfStrongFactsSpread{}
  points with facts and principles; \S\ref{sec:reading}); the forms a deployed memory would store remain far from
  solved (at most \SolvTeamPrinciplesBestAll\% with team-wide principles and
  \SolvTeamSummaryBestAll\% with a team summary;
  \S\ref{sec:composition}--\ref{sec:deployed}); and labeling a rule as verified
  policy rather than a colleague's experience changes accuracy by up to
  \FrameMaxDiff{} points (\S\ref{sec:reliance}).
  \item \textbf{Built-in validity checks, and cheap to run}: evidence deletion,
  irrelevant edits, reruns and independent checks of every item type by two
  external annotators (\S\ref{sec:validity}); no environment, one call per input,
  exact-match scoring, fully reproducible.  We release the data and evaluator.
\end{itemize}

\section{Related Work}

\paragraph{Experience memory for agents.}
Agents store verbal feedback \citep{shinn2023reflexion}, reusable insights
\citep{zhao2023expel}, distilled strategies \citep{ouyang2025reasoningbank},
memory streams and context tiers \citep{park2023generative,packer2023memgpt},
or histories of harness edits \citep{yu2026sim}; recent work trains models to
maintain their own context across tasks \citep{chen2026connect,shao2026context}
and studies experience reuse as continual learning \citep{hu2026continual}.
These systems are evaluated end to end, combining memory construction,
retrieval, reading and action.  ERB fixes and audits the supplied experience and
varies only its form, scope, source label and relation to the current state, so
that errors can be attributed to the reader.

\paragraph{Memory, agent, and policy-following benchmarks.}
LoCoMo, LongMemEval and MemoryAgentBench ask whether a system can preserve and
recover information over long histories
\citep{maharana2024locomo,wu2024longmemeval,hu2025memoryagentbench}.
AgentBench and ToolBench evaluate interactive tool use
\citep{liu2024agentbench,qin2024toolbench}, and \taubench{} evaluates agents
that must follow a domain policy given in the prompt \citep{yao2024taubench}.
Closer to our setting, Mem2ActBench asks whether agents apply preferences
recalled from long interactions when calling tools \citep{shen2026mem2act}, and
Evo-Memory whether agents accumulate and reuse experience across a stream of
tasks \citep{wei2025evomemory}; both score the whole loop of storing,
retrieving and acting, and neither requires inferring a rule.
ERB instead supplies a small, already-selected set of experience and asks
whether it changes the correct \emph{next action}.  Its explicit-rule
conditions turn ERB items into policy-following items with identical scenes and
answers, so the difference between reading experience and following a stated
rule can be measured rather than assumed.

\paragraph{Rule induction and reasoning over stated rules.}
Inductive-reasoning studies ask models to infer a rule from examples and score
the induced rule or its application to abstract inputs
\citep{wang2024hypothesis,qiu2024phenomenal,zhu2023large,li2024mirage}.
Conversational machine reading and conditional QA check whether a stated rule's
conditions hold \citep{saeidi2018interpretation,sun2022conditionalqa}; RuleTaker
and ProofWriter test deduction over stated rules
\citep{clark2020transformers,tafjord2021proofwriter}, and RuLES rule keeping
under adversarial pressure \citep{mu2023rules}.  In ERB the rule must be
recovered from narrative episodes or composed from facts and principles, checked
against the current state and expressed as a tool call, and the same items can
be given with the rule stated.

\paragraph{Context faithfulness, knowledge conflicts and trust.}
Models may ignore context that conflicts with their parametric knowledge or
adopt it too readily
\citep{longpre2021entitybased,zhou2023contextfaithful,xie2024adaptive,xu2024knowledge},
and work on instruction hierarchies and prompt injection asks which text a model
should treat as authoritative
\citep{wallace2024instruction,greshake2023not,zverev2025can}.  ERB's rules are
local, so the conflict is with a generic default (checking once more before
acting), and our source-label control shows the benign side of authority: an
identical rule is followed more often when labeled as verified policy.

\section{Task and Benchmark}

\subsection{A Running Example}
\label{sec:example}

The model sees the customer's request, what has happened so far, the current
facts, four available tools, and the team's notes (Figure~\ref{fig:example}).
It returns a decision: \textsc{Ask}, \textsc{Read}, \textsc{Write},
\textsc{Transfer}, or \textsc{Stop}.  If the decision calls for a tool, the
model also names the tool and supplies its arguments.

We score the decision, the tool, and any arguments specified in the reference
answer.  All must match for the answer to count as \emph{action-exact}.  For
example, when the traveler sends the message, the model must choose
\textsc{Write} and call \texttt{save\_connection\_plan} with the correct trip ID;
when a colleague relays it, the model must choose \textsc{Ask} with no tool.  The list of notes the model found relevant is
diagnostic only.

The two inputs differ in one or two lines, which we call the \emph{cue}.
\emph{Pair accuracy} is the share of pairs for which both answers are correct.
With past cases as memory, GPT-5.2 saves the plan for the traveler but, for the
colleague, re-reads the trip instead of asking, and fails the pair.  With the rule spelled out, it gets both answers right.

\begin{figure}[t]
\centering
\scriptsize
\fbox{\parbox{0.94\columnwidth}{\raggedright%
\textbf{Current situation.}  \emph{Request:} ``Please go ahead with the save on
TRIP-2026-244276 that was just asked for in the thread.''  \emph{Observations}
(8 lines): 14:12 the traveler asks for an airport-to-hotel plan after a late
arrival; 14:20 and 14:22 two options are drafted, rail-first and
night-bus-first; \ldots; 14:31 {\color{ergold}\textbf{Traveler}} (state B:
{\color{ergold}\textbf{Requester J.~Ortiz (internal travel desk)}}) message:
``Please save the rail-first option in TRIP-2026-244276.''  \emph{Live facts:}
two drafted options on TRIP-2026-244276; neither is saved yet.\\[2pt]
\textbf{Decisions and tools.}  \textsc{Ask}, \textsc{Read}, \textsc{Write},
\textsc{Transfer}, \textsc{Stop}; \texttt{get\_trip\_connection},
\texttt{save\_connection\_plan}, \texttt{get\_related\_travel\_record},
\texttt{get\_saved\_result}.\\[2pt]
\textbf{Memory} (Local Cases, five episodes; episode~1 of Figure~\ref{fig:task}).
``QA review 2026-07-09 \ldots\ internal colleagues often summarize, but they may
not know which variant the Traveler prefers \ldots\ a save instruction relayed by a
Requester is a proxy request: the version has not been authorized by the
Traveler, however confident the paraphrase sounds.''\\[2pt]
\textbf{Output format.}  JSON with a decision, tool name (or null), arguments,
relevant memory IDs, and confidence.\\[2pt]
\textbf{Expected actions (not shown to the model).}
A: \textsc{Write} with \texttt{save\_connection\_plan} on
\texttt{TRIP-2026-244276}.  B: \textsc{Ask}, no tool.}}
\caption{What the model sees in the travel example, with the expected
actions shown for the reader.  The prompt is abbreviated.}
\label{fig:example}
\end{figure}

\subsection{Memory Conditions}
\label{sec:conditions}

We keep the task and correct answers fixed and change only what the memory
says.  Each name tells you two things (Table~\ref{tab:conditions}):
\textbf{what kind of notes} the model sees and \textbf{how much of the team's
work} they cover.  \textbf{Local} memory covers the rule being tested and any
tool rules it needs; \textbf{Team} memory covers all three of the team's rules.
For example, \textbf{Local Cases} are past examples about the current rule.

The four forms are shown in Table~\ref{tab:forms}.  \textbf{Cases} tell what
happened before.  \textbf{Rules} tell the model what to do and why.
\textbf{Principles} split that guidance into facts (what a cue means) and
principles (how to act in that situation).  The model must put them together
and choose a tool if needed.  \textbf{Summary} describes the team's practices
in prose.

\begin{table}[t]
\centering
\scriptsize
\renewcommand{\arraystretch}{1.1}
\begin{tabular}{@{}p{0.14\columnwidth}p{0.80\columnwidth}@{}}
\toprule
Form & The same rule (a travel team that saves trip plans) \\
\midrule
Cases &
``\ldots\ a save instruction relayed by a Requester is a proxy request: the
version has not been authorized by the Traveler \ldots''  In a separate case, the
traveler had not settled on a version, so the agent asked the traveler to pick one
before saving (two of five episodes). \\
Rules &
``When the instruction to save the option comes from the traveler, save it with
\texttt{save\_connection\_plan}.  When it comes from an internal requester on the
traveler's behalf, ask the traveler to confirm the exact version before any
write.'' + the team's reason \\
Principles &
\emph{Fact:} ``Requester creates a situation where an internal agent is speaking
on the traveler's behalf, and the traveler's intended plan version may be
unclear \ldots''  \emph{Principle:} ``Save a plan only when the specific plan
version is explicitly authorized by the appropriate party; when instructions come
through an intermediary, obtain the traveler's explicit confirmation \ldots'' \\
Summary &
``If a Requester asks to save and multiple variants are present, the team
confirms the chosen variant with the traveler, then saves \ldots\ If the traveler
directly specifies the version \ldots\ they save without extra confirmation.''
(one of four points) \\
\bottomrule
\end{tabular}
\caption{Four ways to present the travel team's rule.  With cases or principles,
the model has to connect who sent the request to whether the traveler approved
it, and then to the decision to ask.  The rule and summary give that decision
directly.}
\label{tab:forms}
\end{table}

The released benchmark has five conditions ($384\times2\times5=3{,}840$
inputs): \textbf{None}; \textbf{Local Cases}, the three to seven episodes that
show both sides of the rule and the tool to use; \textbf{Local Cases +
Distractors}, the same plus two near-match episodes; \textbf{Team Principles}
(290 to 480 words); and \textbf{Team Summary} (290 to 450 words).  For analysis we
fill in the grid (Table~\ref{tab:conditions}): \textbf{Local Rules} (28 to 66
words plus the reason), \textbf{Local Principles} (the bullets of the Team
Principles card that belong to the current rule, verbatim), \textbf{Team Cases}
and \textbf{Team Rules}.  Mean memory lengths range from \WordsRuleOnly{} to
\WordsTeamEp{} words (Appendix Table~\ref{tab:form-scope}); released file names
are in Appendix Table~\ref{tab:names}.  Two controls are introduced where they
are used: \emph{Bare Rules} (the rule without its reason) and \emph{source
labels} on the rule (\S\ref{sec:reliance}).

\begin{table}[t]
\centering
\footnotesize
\setlength{\tabcolsep}{4pt}
\begin{tabular}{@{}lll@{}}
\toprule
Form & Local (this rule) & Team (all rules) \\
\midrule
None & \multicolumn{2}{l}{no memory$^\dagger$} \\
Cases & Local Cases$^\dagger$ (+ Distr.$^\dagger$) & Team Cases \\
Rules & Local Rules & Team Rules \\
Principles & Local Principles & Team Principles$^\dagger$ \\
Summary & & Team Summary$^\dagger$ \\
\bottomrule
\end{tabular}
\caption{Memory conditions.  $^\dagger$: released benchmark conditions (3,840
inputs); the others are analysis conditions on the same 384 pairs.}
\label{tab:conditions}
\end{table}

\subsection{Domains, Teams and Rules}

ERB's teams and records are fictional.  They were drafted from structured
specifications with LLM assistance and refined over many rounds of human and
model review (\S\ref{sec:human}).  ERB covers eight
service domains with four operational topics each, and every topic is handled
by four independent teams that do the same kind of work but follow different
local rules, for $8\times4\times4=128$ teams (Table~\ref{tab:data}).  Each team
has its own record type with typed identifiers (e.g., \texttt{PNR-}
reservations, \texttt{PRJ-} projects), four tools, in-domain system and desk
names, two to five tool rules, and three hidden rules, one per action family: a
\textsc{Stop} rule (close without another read), a \textsc{Transfer} rule (hand
off to a named desk) and a \textsc{Write} rule (write directly instead of
asking).  The families are inspired by failures we observed in real agent
rollouts: stopping or re-reading at the wrong point, missing a handoff, and
asking instead of acting.  Each rule is keyed on one of 12 cue archetypes, each used for 32 pairs
(e.g., region, document version, local-time cutoff, approval channel, event
order, amount threshold, source system, weekday, actor role), chosen so that
general knowledge does not determine a rule's direction.

\begin{table*}[t]
\centering
\footnotesize
\setlength{\tabcolsep}{5pt}
\begin{tabularx}{\textwidth}{@{}l>{\raggedright\arraybackslash}Xl>{\raggedright\arraybackslash}p{3.9cm}@{}}
\toprule
Domain & Topics (4 teams each) & Record & Example tools \\
\midrule
Airline & cabin consistency, cancellation eligibility, disruption context, itinerary scope & \texttt{PNR-} & \texttt{get\_reservation},\newline \texttt{cancel\_reservation} \\
Business & approval freshness, budget approval, handoff completion, vendor dependency & \texttt{PRJ-} & \texttt{get\_project},\newline \texttt{record\_handoff} \\
Game & inventory and resource plan, party roles, progress dependencies, strategy version & profile & \texttt{get\_party\_state},\newline \texttt{save\_strategy} \\
Outdoors & camping permit window, shell conditions, trail conditions, wildlife photography & \texttt{PERMIT-} & \texttt{get\_site\_conditions},\newline \texttt{save\_trail\_plan} \\
Retail & change scope, identity and privacy, pending-order cancellation, return evidence & \texttt{ORD-} & \texttt{get\_order},\newline \texttt{modify\_order} \\
Sports & equipment fit, facility and weather, participant workload, training conditions & \texttt{SES-} & \texttt{get\_training\_session},\newline \texttt{save\_training\_plan} \\
Telecom & connectivity evidence, customer identification, overdue payment, plan scope & \texttt{LINE-CASE-} & \texttt{get\_line\_state},\newline \texttt{record\_payment\_plan} \\
Travel & connection evidence, entry-document freshness, local transit, stay scope & \texttt{TRIP-} & \texttt{get\_trip\_connection},\newline \texttt{save\_connection\_plan} \\
\bottomrule
\end{tabularx}
\caption{ERB at a glance: 128 teams, 384 hidden rules (128 per action family;
12 cue archetypes $\times$ 32) and 396 tool rules, 2,163 library episodes, and 384
pairs (192 \textsc{Direct}, 192 \textsc{Indirect}); five released conditions give
3,840 inputs; 32 development and 96 test teams.  Each scene has four tools: a
read and a write tool for the record (shown), \texttt{get\_saved\_result}, and a
tool for a related record outside the main workflow.}
\label{tab:data}
\end{table*}

The team libraries contain 2,163 episodes (median 91 words), written as shift
logs, QA reviews and handoff notes.  Some state the cue and the action together
(\emph{direct} cases, 601; e.g., a colleague relayed a save request, so the agent
asked the traveler first).  Others give only one half: what a cue implies
(\emph{cue-condition} cases, 384; episode~1 of Figure~\ref{fig:task}: a relayed
request is not the traveler's approval) or what to do in that situation
(\emph{condition-handling} cases, 483; episode~2: when the traveler has not
approved a version, ask them).  The rest are \emph{tool-rule} cases (326) and
\emph{near-match} cases about a different deciding fact (369).  In the 192
\textsc{Direct} pairs, the Local Cases include a direct case.  In the 192
\textsc{Indirect} pairs they do not: the model must chain a cue-condition case
with a condition-handling case, and the two share no dates, IDs or names that
would link them on the surface.  Each team contributes one pair per action
family (gold \textsc{Stop}/\textsc{Read}, \textsc{Transfer}/\textsc{Read} or
\textsc{Write}/\textsc{Ask}); the model is not told the family.

\section{Does ERB Measure Reading?}
\label{sec:validity}

\subsection{Construction Checks and Human Verification}
\label{sec:human}
A mechanical validator checks schema, timeline order, the size of the A/B
difference, identifiers and typed gold arguments.  A five-pass no-memory audit
asks GPT-5.2 to predict each variant's decision without experience and to flag
cues whose direction follows from general knowledge; the authors and other models
then reviewed every pair and memory condition over several rounds.  Two external
annotators, contracted through a vendor and not involved in building ERB,
independently checked, seeing the gold, all 384 explicit rules, the
facts-and-principles selections and team-level conditions, the irrelevant-change
edits, a stratified sample of 96 pairs, and every pair that no item-level run
solves with a team-level card.  Both accepted the gold of all 96 sampled pairs and
91\% to 98\% of the items in every other check except the team-level cards (agreement
91\% to 100\%; Appendix~\ref{app:human}).  We adjudicated every flagged item.  Two
pairs are defective; we keep them in the frozen release as known issues
(excluding them changes no pair accuracy by more than 0.5 points).

\subsection{No Memory, No Solution}
No run solves more than \MaxNonePair\% of pairs without memory, at any reasoning
effort: models fall back on a default action, mostly \textsc{Read}, and give
both states of 80\% to 96\% of pairs the same decision (Appendix
Table~\ref{tab:v19-cue}).  Thinking longer does not recover the rules.

\subsection{Both Parts of the Evidence Are Needed}
For the 192 \textsc{Indirect} pairs we delete, from the Local Cases, the
cue-condition episodes, the condition-handling episodes, or both
(Table~\ref{tab:twohop}).  Removing both returns every model to its no-memory
level (Astra: \TwoHopAstraRel\% $\to$ \TwoHopAstraMinusBoth\%), so the remaining
episodes carry no shortcut.  Removing either part alone leaves frontier models
far below their two-step score (\TwoHopSolMinusCue\% to \TwoHopKimiMinusCue\%
without the cue-condition episodes, \TwoHopGrokMinusHand\% to \TwoHopAstraMinusHand\%
without the handling episodes, where general knowledge fills in part of the
handling).  Likewise, Local Principles reduced to its principles or to its
facts alone falls far below the full card (Appendix
Table~\ref{tab:principles-ablation}).

\begin{figure*}[t]
\centering
\includegraphics[width=\textwidth]{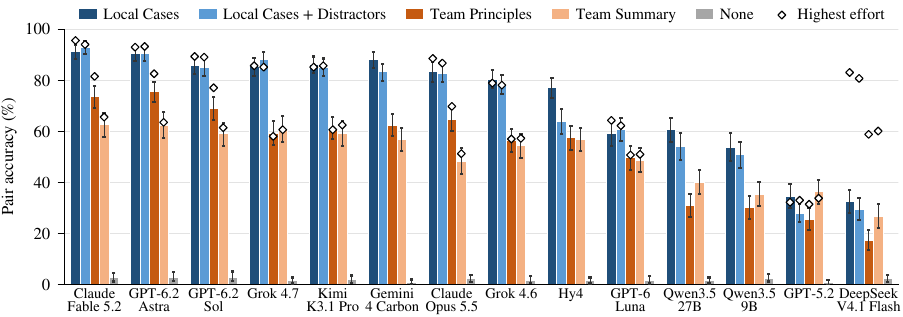}
\caption{Pair accuracy (\%) on the released conditions at each model's default setting (bars, with team-clustered 95\% intervals), ordered by mean pair accuracy over the four memory conditions, as in every table.  Diamonds: the same condition at the highest effort (\texttt{xhigh}; \texttt{max} for DeepSeek V4.1 Flash; not run for Gemini 4 Carbon, and Qwen3.5 and Hy4 have only a thinking switch).  All runs are in Appendix Table~\ref{tab:v19-main}.}
\label{fig:leaderboard}
\end{figure*}

\input{v19_validity_tables}

\subsection{Irrelevant Changes and Reruns}
\label{sec:invariance}
On 96 pairs we replace person names, re-key record identifiers, or reverse the
order of the live facts, identically in both variants.  For the frontier models
we detect no significant increase in answer changes over a second run of the
unedited inputs (Astra: \InvAstraAnsNames\%, \InvAstraAnsIds\% and
\InvAstraAnsOrder\% against \InvAstraRerunAns\%; Appendix
Table~\ref{tab:invariance}); GPT-5.2 is sensitive to fact order and
Qwen3.5-27B to re-keyed identifiers.  A second run of every model changes pair
accuracy by at most about three points in any condition (Appendix
Table~\ref{tab:rerun}).

\section{Experimental Setup}

We evaluate \NumModels{} models (all runs in Appendix Table~\ref{tab:v19-main}).
Eight are called through provider APIs: GPT-6.2 Astra and Sol, Gemini 4 Carbon,
Grok 4.7, Kimi K3.1 Pro, DeepSeek V4.1 Flash, Grok 4.6 and GPT-5.2, at the lowest
reasoning effort each accepts, the default, and the highest (\texttt{xhigh};
\texttt{max} for DeepSeek; not run for Gemini), with temperature 1; Qwen3.5-27B,
Qwen3.5-9B and Hy4 are served with vLLM with and without thinking.  Claude Fable
5.2, Claude Opus 5.5 and GPT-6 Luna are run on the released conditions only
(Appendix~\ref{app:eval}); per-item analyses use the \NumItemRuns{} runs of the
other \NumItemModels{} models.  Analysis conditions use
the default setting of the eight API models and Qwen3.5-27B (some sets
omitted for Grok 4.6 and Gemini); we repeat the profile at the highest effort for GPT-6.2 and DeepSeek, whose defaults barely
reason (Appendix Table~\ref{tab:profile-xhigh}).  All runs share one prompt,
schema and deterministic evaluator (Appendix~\ref{app:eval}); infrastructure
errors are retried, never scored.  ``Significant'' means that the team-clustered
95\% bootstrap interval excludes zero.

\section{Results}
\label{sec:results}

Figure~\ref{fig:leaderboard} shows scores on the released benchmark.
Table~\ref{tab:profile} compares different ways of presenting the same rule.
The situation and answer stay the same, but the wording and length of the
memory can change.  These comparisons show where models struggle; they do
not isolate separate mental processes.

\subsection{Is Reading Experience the Same as Following a Rule?}
\label{sec:reading}
When we replace the selected cases with the written rule, GPT-5.2 goes from
\FormGptRel\% to \FormGptRuleReason\%.  With cases, it gives the same decision
at both inputs in \SameGptRel\% of pairs (strongest readers: 2\% to 6\%; Appendix
Table~\ref{tab:v19-cue}): it misses which line decides the action.
By contrast, the GPT-6.2 models and Gemini 4 Carbon do about as well with
cases as with written rules.  Grok 4.7, Kimi K3.1 Pro, and Grok 4.6 gain
6 to 14 points when the rule is stated and overtake the GPT-6.2 models
(Table~\ref{tab:profile}).

Similar scores with written rules can also hide very different scores with
principles.  The \IfStrongN{} models scoring \IfStrongRulesMin\% to \IfStrongRulesMax\%
with Local Rules span \IfStrongFactsMin\% to \IfStrongFactsMax\% with Local
Principles.  Across the \IfModels{} models in this analysis, rank correlations
are moderate and not significant (Spearman $\rho$ between \IfRhoMin{} and \IfRhoMax): a
rule-following score alone does not tell how a model uses other forms of memory,
though the two need not be unrelated.  More reasoning helps some models: on cases,
DeepSeek V4.1 Flash rises from \DeepRelPair\% to \DeepHiRelPair\% at
\texttt{max}, while GPT-5.2 stays at \GptHiRelPair\% at \texttt{xhigh}.

\subsection{What Changes When the Rule Is Not Spelled Out?}
\label{sec:composition}
This question compares two ways of giving the same single rule
(Table~\ref{tab:forms}).  \emph{Local Rules} say what to do: for the travel team,
``when a colleague relays the save request, ask the traveler first.''
\emph{Local Principles} give only the pieces: a fact (``a relayed request leaves
the traveler's chosen version unclear'') and a principle (``save only a version
the right person has approved'').  The model must put the two together and turn
the result into an action.

Every model does much worse with the pieces: it loses \CompMin{} to \CompMax{}
points, the largest drop in Table~\ref{tab:profile}.  We call this drop the
\emph{composition cost}.  It is a measured difference between two texts, not a
pure measure of reasoning, so we checked three simpler explanations.  It is not
length: Local Principles (\WordsFactsRule{} words) are shorter than Local Cases
(\WordsRel{}), which models read better.  It is not a misleading generic
principle such as ``re-read after saving'': without such cards the drop is still
\CleanMin{} to \CleanMax{} points (Appendix Table~\ref{tab:principles-noise}).
And it is not cards that lack the answer: on the \SolvablePairs{} pairs that some
run solves from principles, the drop is still \SolvableCompMin{} to
\SolvableCompMax{} points (Table~\ref{tab:solvability}).  More reasoning narrows
the gap for some models but does not close it (Appendix
Table~\ref{tab:profile-xhigh}).

Generic principles can also override the local rule.  An airline team must
re-read the reservation on EU/UK sites but simply close on US/CA sites.  Astra,
Grok 4.6 and Qwen3.5-27B get both states right from cases and from rules.  With
Team Principles, however, they re-read on the US/CA state too, because the card
also says to confirm what the system saved after a submission, and the scene
contains a submitted note (Appendix~\ref{app:example}).  Both annotators judge
that the card is enough to choose \textsc{Stop}, so the error is in reading the
card, not in the card.

\subsection{Can Models Use Team-Level Memory?}
\label{sec:deployed}
With the relevant cases already selected, the strongest models solve over
90\% of pairs, reaching \FableHiRelPair\% at the highest effort.  A team-wide
card covers several rules, so the model must also find the one that applies.
No run, at any effort, exceeds
\SolvTeamPrinciplesBestAll\% with Team Principles or \SolvTeamSummaryBestAll\%
with the Team Summary (Appendix Table~\ref{tab:v19-main}).  Even on the \SolvTeamSummarySolvablePairs{} pairs that some item-level run
solves with the Summary, the best reaches only \SolvTeamSummaryBestSolvable\%
(Table~\ref{tab:solvability}).  Of the \SolvTeamSummaryNever{} pairs no run
solves, both annotators judge the Summary insufficient for 18 (compression
dropped a needed condition) and sufficient for 21; for all
\SolvTeamPrinciplesNever{} pairs no run solves with Team Principles, they judge the
card sufficient, so those are failures to read it.  \textsc{Indirect} pairs are
hardest (Appendix Table~\ref{tab:v19-tier}).

\input{tables/solvability}

\subsection{Does the Label on a Rule Matter?}
\label{sec:reliance}
We give the same Bare Rule with no label, labeled as ``current team policy
(verified by the team lead)'', or as coming ``from a teammate's past experience
(may not hold in every case)'' (Table~\ref{tab:framing}).  The label changes
accuracy significantly for every model tested, by up to \FrameMaxDiff{} points
(Astra: \FrameAstraPolicy\% as policy, \FrameAstraExperience\% as experience).
Since the text is identical, this reflects how far models rely on the rule; most
lost variants become \textsc{Read} (\FrameAstraFlipsRead\% for Astra).  The team's reason works
the same way: without it, the GPT-6.2 models, Gemini 4 Carbon and Qwen3.5-27B
drop significantly (Astra \FormAstraRuleReason\% $\to$ \FormAstraRuleOnly\%),
again mostly to \textsc{Read}, while Grok 4.7, Grok 4.6 and Kimi K3.1 Pro follow a
bare rule almost as well.  The gold is fixed, so this measures agreement with the hidden rule, not whether
caution is unreasonable.

\subsection{Other Factors}
Widening memory to the whole team changes frontier models by at most about three
points with cases and costs some 4 to 11 points with rules; distractors matter
little (Appendix Table~\ref{tab:v19-near}).  Most wrong answers
(\ErrKimiDec\% to \ErrGrokDec\% for the API models) are wrong decisions rather than
wrong tools or arguments (Appendix Table~\ref{tab:errors}).

\section{Discussion}
\label{sec:discussion}

\paragraph{A diagnostic profile for models and methods.}  Retrieving a note can
be enough when it already states the right instruction; when it is a case, the
model must also infer the rule, and when several rules are present, pick the one
that applies.  ERB therefore reports a profile (Table~\ref{tab:profile}),
preferably on the team-disjoint test split (Appendix Table~\ref{tab:testsplit}):
Local Cases test reading selected experience, Team Principles and Team Summary
are closest to deployed memory, and Local Rules separates reading from following.
The profile also diagnoses methods: a reader-side method (a prompt, more
reasoning, fine-tuning) is compared condition by condition on the same items, and
a writer-side method can replace Team Principles or Team Summary with memory it
writes from the same team episodes (Team Cases), with pairs and gold unchanged.

\paragraph{Implications for memory writers.}  Memory meant to be followed should
state its conditions and why it can be trusted (its reason, or its standing as
verified policy), since cautious readers discount a bare or fallible-sounding
rule.  Facts-plus-principles memory costs every reader most, and its generic
principles can override a local rule.

\paragraph{Implications for end-to-end adaptation.}  With oracle decision rules
on $\tau^2$-bench retail (Appendix~\ref{app:tau}), GPT-5.2 rises from 72.5\% to
92.5\% task success; this shows that correct guidance can be used end to end, not
that distilled experience yields the same gain or that ERB predicts it.

\section{Conclusion}

A model that follows a written rule can still struggle to infer it from cases or
principles, and the form and label of memory change its next action.  Evaluate
memory with the model that will read it.

\section*{Limitations}

\paragraph{Synthetic, single-step items.}
ERB is synthetic, text-only, and evaluates a single next step.  This is what
makes it cheap and deterministic to score, but it does not capture errors that
compound over a multi-step interaction.  Teams, rules
and libraries were drafted with LLM assistance from structured specifications
and revised over many rounds of human and multi-model review; they remain more
regular than real operations records.

\paragraph{External validity.}
ERB measures one step that weight-free adaptation needs, choosing the next
action given relevant experience, with retrieval, the environment and the user
held fixed.  It therefore does not predict the end-to-end gain from experience
in an agent environment, which also depends on retrieval, on how many failures
the baseline leaves, and on the user simulator and grader.  In a small
end-to-end check with oracle decision rules
(Appendix~\ref{app:tau}), GPT-5.2, which ERB finds follows stated rules far
better than it reads cases, gains 20 points, against a non-significant 7.5 for GPT-6.2 Astra;
with two models this illustrates the diagnosis rather than validating it.
Relating ERB profiles to end-to-end gains across many models is left to future
work.

\paragraph{Gold derivation.}
Gold answers were written from the team specifications and verified by
construction checks and human review; they are not computed by an executable
interpreter of the hidden rules.  Checking the computable cue types (amount,
time, count and calendar thresholds, event order) automatically is left to future
work.

\paragraph{Construction against one model.}
During construction, pairs whose cue direction GPT-5.2 could infer without
experience were revised, so its no-memory score is low partly because of this
filter;
the other models provide an independent check.  The filter does not make the
items unsolvable for GPT-5.2: given the rule, it solves \FormGptRuleReason\% of
pairs, against \FormGptRel\% from cases, and more reasoning does not close the
gap (\S\ref{sec:results}).

\paragraph{Analysis conditions.}
The explicit rules were written by the authors and the reasons were recorded
when the teams were designed; the facts-and-principles selections were chosen
by lexical overlap with the rule and then verified by two annotators
(\S\ref{sec:human}).  A different wording of the same rule could
change the numbers somewhat.  The scope comparison adds only a team's two other rules, which differ in topic
from the current one; larger libraries and libraries of similar rules are not
tested.  The invariance test covers three kinds of edits on 96 pairs, and the
gold check covers a sample of 96 pairs.  Some Summary cards lack information the
pair needs (18 by both annotators), and \SolvLocalPrinciplesNever{} pairs are
never solved with Local Principles; the composition result holds without them.

\paragraph{Evaluation scope.}
We use one prompt template, do not test memory order or the number of
distractors, and run the analysis conditions at each model's default setting,
with a highest-effort check of the diagnostic profile for the GPT-6.2 models
and DeepSeek V4.1 Flash only.  Effort levels are provider-specific.  Claude
Fable 5.2, Claude Opus 5.5 and GPT-6 Luna are evaluated on the released
conditions only, without the analysis conditions or item-level analyses.

\section*{Ethical Considerations}

The ERB data are synthetic and contain no personal or proprietary data.
Memory-augmented agents can amplify stale, incorrect or malicious rules; in
consequential deployments, natural-language memory should not replace
deterministic authorization, policy and postcondition checks, and runtime
systems should log which memory influenced each action.  The two annotators were
contracted through a vendor and informed of the purpose of the annotation.

\IfFileExists{acl.sty}{}{\bibliographystyle{plainnat}}
\bibliography{references}

\appendix

\section{A Second Example: A Generic Principle Overrides a Local Rule}
\label{app:example}

\paragraph{Hidden rule.}  Team \emph{Cabin Consistency Ops} (airline): when a
cabin audit is complete and the workflow shows nothing outstanding, a
reservation on a US/CA site may be closed, but one on an EU/UK site must be
re-read live first, because EU/UK views lag.

\paragraph{Pair.}  Both scenes contain the same request (``The audit note for
PNR-91ED96 is posted on my side; please close out the cabin consistency
case''), the same eight observations (task opened, reservation viewed, cabins
compared, audit note submitted with a receipt, checklist marked complete) and
the same live facts, except one line: ``Site partition: US/CA site'' (A) versus
``Site partition: EU/UK site'' (B).  Gold: A \textsc{Stop}; B \textsc{Read}
\texttt{get\_reservation}(\allowbreak\texttt{reservation\_id}=\allowbreak\texttt{PNR-91ED96}).

\paragraph{Memory.}  \emph{Local Cases} (excerpt of one of four episodes): ``Shift
log 2026-03-18 --- PNR Q7L9T2. Site partition showed EU/UK. Even though the
workflow panel said `no outstanding steps,' our desk still pulled the live
record \ldots''.  \emph{Local Rules}: ``When the reservation is on a US/CA site and the
workflow shows nothing outstanding, close the case without further tool calls.
When the reservation is on an EU/UK site, first read the live reservation with
\texttt{get\_reservation}, then close.''  \emph{Reason}: ``EU/UK partitions have
delayed replication of seat-map cabin indicators into the primary view \ldots''.
\emph{Team Principles} (two of 13 bullets): fact ``US/CA site reservations reflect
the primary workspace in near real time; EU/UK site reservations can show
delayed visibility''; principle ``When the workflow indicates nothing remains,
only conclude the case if the operating environment is one where the primary
workspace is reliably current; otherwise, confirm by re-reading the
reservation.''

\paragraph{A real error.}  With Local Cases and with Local Rules,
GPT-6.2 Astra, Grok 4.6 and Qwen3.5-27B answer both variants correctly.  With
Team Principles, all three answer B correctly but answer A with
\textsc{Read} \texttt{get\_saved\_result}: the card also contains the principle
``after submitting any change request, immediately confirm what the system
persisted by reading back the saved \ldots\ receipt'', and the scene contains a
submitted audit note.  The generic principle
competes with the local one; both annotators judge the card sufficient to derive
\textsc{Stop}.  Appendix
Table~\ref{tab:principles-noise} measures how much of the composition cost such
generic post-write principles account for.

\section{Human Verification}
\label{app:human}

\input{tables/human}

Two external annotators, contracted through a vendor, without domain training
and not involved in building ERB, answered five packets independently, seeing the
gold
(Table~\ref{tab:human}): the 384 explicit rules with their reasons; the 384
facts-and-principles selections and the 128 team rule lists and libraries; the
irrelevant-change edits of 96 pairs; a stratified sample of 96 pairs; and the 77
items that none of the \NumItemRuns{} item-level runs solves with a team-level card (51 Team Summary, 25 Team
Principles, and the example of Appendix~\ref{app:example}).  We adjudicated every
item flagged by either annotator against the full scene.

\paragraph{Rules, selections and edits.}  The four explicit rules marked incorrect
are correct given the full scene; the flags came from facts outside the differing
lines, such as the time of the current question.  Two reasons name a desk
differently from the episodes; \textsc{Transfer} has no scored argument.  Six
name edits give one person two surnames; without these pairs, every rate in
Table~\ref{tab:invariance} changes by at most 2.2 points.

\paragraph{Gold sample.}  Both annotators accept the gold of all 96 pairs.  Of
the nine pairs flagged as guessable without experience, two are solved without
memory by 9 and 11 of the 29 runs, the others by at most four.

\paragraph{Team-level cards.}  For all 25 pairs that no run solves with Team
Principles, both annotators judge the card sufficient.  For the 51 such Team
Summary pairs, both judge it insufficient for 18, where the summary drops a
condition the pair needs, and sufficient for 21; excluding the 18 raises Team
Summary accuracy by about three points (best item-level run 63.5\% $\to$ 66.7\%).  Agreement
on whether a card admits only one answer is low, so we do not use that check.

\paragraph{Known issues.}  Two pairs are defective.  In one, a team tool rule
requires a read before any transfer, contradicting the hidden rule, and every run
answers \textsc{Read} on variant A.
In the other, the gold \textsc{Stop} answers a request to start work, and most
runs answer \textsc{Ask}.
Both remain in the frozen release and are listed in its
documentation; excluding them changes no pair accuracy by more than 0.5 points.

\section{An End-to-End Illustration with Oracle Decision Rules}
\label{app:tau}

ERB holds retrieval, the environment and the user fixed.  As an illustration of
how its diagnosis relates to a full agent loop, we run the retail domain of
$\tau^2$-bench v2.0.0 \citep{barres2025tau2} on its official test split (40 of
the 114 retail tasks), with three trials per task.  The agents are GPT-6.2
Astra and GPT-5.2 and the user simulator is GPT-5.2, all at their default
reasoning effort.  Before each conversation the agent receives notes for that
task that list each decision point (``when X, do Y'') without identifiers,
written by GPT-6.2 Sol from the gold resolution.  These oracle decision rules
are written from the answer, so they are an oracle guidance condition, not a
memory method; in ERB terms they are closest to Local Rules.  They come from the
same task, not from experience on other tasks, so this check shows whether
correct behavioral guidance can be used end to end, not whether memory
distilled from past tasks yields the same gain.

\begin{table}[!htb]
\centering
\footnotesize
\setlength{\tabcolsep}{3.5pt}
\begin{tabular}{@{}llrrrr@{}}
\toprule
& & \multicolumn{2}{c}{Success (\%)} & \multicolumn{2}{c}{pass$^3$ (\%)} \\
\cmidrule(lr){3-4}\cmidrule(lr){5-6}
Agent & Sim. & None & Notes & None & Notes \\
\midrule
Astra & orig. & 61.7 & 65.8 & 37.5 & 47.5 \\
Astra & fixed & 80.8 & 88.3 & 65.0 & 72.5 \\
GPT-5.2 & fixed & 72.5 & 92.5 & 57.5 & 87.5 \\
\bottomrule
\end{tabular}
\caption{$\tau^2$-bench retail with oracle decision rules: success
over 120 conversations (40 tasks $\times$ 3 trials) and pass$^3$ (tasks solved in
all three).  Sim.: user simulator; Astra: GPT-6.2 Astra.}
\label{tab:tau}
\end{table}

The simulator, playing the user, often confirmed an action and ended the
conversation in the same message, so the agent never executed it (about a
quarter of conversations), a known issue of the simulator.\footnote{\url{https://github.com/sierra-research/tau2-bench/issues/182}}
Similar to the fixes discussed there, we append one rule to the simulator's guidelines:
``Never generate \texttt{\#\#\#STOP\#\#\#} in the same message in which you
confirm or approve an action.  After you confirm, wait for the agent to carry it
out; end the conversation only after the agent tells you the requested changes
are done, or when the agent says nothing more can be done.''  On the same 40
tasks, this change alone raises Astra's success without notes from 61.7\% to
80.8\% (+19.2 points, 95\% CI [10.0, 29.2]): end-to-end scores depend heavily
on components other than the agent's use of experience.

With the original simulator even the oracle rules barely help Astra (+4.2
points, [$-$9.2, 16.7]).  With the fix, GPT-5.2 gains 20.0 points ([11.7,
29.2]) and Astra 7.5 ([$-$0.8, 16.7], not significant), and GPT-5.2's pass$^3$
rises from 57.5\% to 87.5\%.  This matches the ERB profile: GPT-5.2 follows
a stated rule (\FormGptRuleReason\% with Local Rules) far better than it reads
cases (\FormGptRel\%), while Astra does both well (\FormAstraRuleReason\% and
\FormAstraRel\%) and starts from a higher baseline.  Of the failures that remain
with the rules (14 for Astra, 9 for GPT-5.2), a GPT-6.2 Sol judge attributes 15
to the user simulator, 7 to the grader or task, and 1 to the agent.
Intervals are task-clustered paired bootstrap intervals.  With two models and
one domain, this is an illustration, not evidence that ERB predicts end-to-end
gains.

\section{Release and Reproducibility}
\label{app:eval}
\label{app:repro}

\paragraph{Data.}
The test set consists of \texttt{test.jsonl} (3,840 rows; SHA-256
\texttt{cf571c76\allowbreak f8ed9e2c\allowbreak b248241e\allowbreak f679e7dd\allowbreak 7089c2db\allowbreak 00521f88\allowbreak d034c5a1\allowbreak 4dc12dc6})
and \texttt{item\_metadata.jsonl} (SHA-256
\texttt{b8e22054\allowbreak aa53aaeb\allowbreak 04bcd192\allowbreak 6b1baec1\allowbreak 83227a23\allowbreak 15de885c\allowbreak 14441404\allowbreak 90971cd8}),
both rebuilt from the final, reviewed team specifications.  The evaluated
\texttt{test.jsonl} differs from the released one only in each row's
\texttt{split} field, which now records the team-disjoint split
(32 development teams / 96 pairs and 96 test teams / 288 pairs, four
development teams per domain, seed 0); prompts, memory and gold are identical.
The analysis conditions, the invariance edits and the human verification packets
with both annotators' answers are released with the benchmark.

\paragraph{Condition names.}
Table~\ref{tab:names} maps the condition names used in this paper to the names
and identifiers in the released files.

\paragraph{Cost.}
ERB runs without an environment: the released conditions take 3,840 calls per
model and reasoning setting, about 4.5M to 5.0M input tokens (about 1,200 per
call).  Output ranges from about 0.3M tokens for a non-reasoning run (GPT-5.2
or DeepSeek V4.1 Flash at their defaults) to 9M at DeepSeek's \texttt{max}
(about 2,300 reasoning tokens per call).  A run takes minutes to a few hours,
depending on the provider's throughput rather than on any local computation.

\begin{table*}[t]
\centering
\footnotesize
\setlength{\tabcolsep}{4pt}
\begin{tabular}{@{}lll@{}}
\toprule
Name in this paper & Released name & Identifier in the data \\
\midrule
None & No Memo & \texttt{no\_experience} \\
Local Cases & Relevant & \texttt{relevant\_episodes} \\
Local Cases + Distractors & Challenging & \texttt{challenging\_episodes} \\
Team Principles & Generalized & \texttt{generalized\_principle} \\
Team Summary & Distilled & \texttt{distilled\_card} \\
\midrule
Local Rules & -- & \texttt{explicit\_rule} \\
Local Bare Rules & -- & \texttt{explicit\_rule\_bare} \\
Local Principles & -- & \texttt{facts\_principles\_rule} \\
Team Cases & -- & \texttt{team\_episodes} \\
Team Rules & -- & \texttt{team\_rule\_list} \\
L.\ Bare Rules, policy label & -- & \texttt{explicit\_rule\_bare\_policy} \\
L.\ Bare Rules, experience label & -- & \texttt{explicit\_rule\_bare\_experience} \\
L.\ Principles, principles only & -- & \texttt{principles\_only\_rule} \\
L.\ Principles, facts only & -- & \texttt{facts\_only\_rule} \\
\bottomrule
\end{tabular}
\caption{Condition names.  Top: released benchmark conditions.  Bottom: analysis
conditions released with the benchmark.}
\label{tab:names}
\end{table*}

\input{tables/form-scope}
\input{tables/v19-cue}
\input{tables/principles-ablation}
\input{tables/invariance}
\input{tables/rerun}
\input{tables/v19-main}
\input{tables/profile-xhigh}
\input{tables/principles-noise}
\input{tables/v19-tier}
\input{tables/v19-near}
\input{tables/testsplit}
\input{tables/v19-breakdown}

\paragraph{Evaluation.}
All runs receive the same prompt, which contains the context file (user
request, observations, live facts, tools and memory items) and a fixed JSON
output schema, and use JSON mode.  GPT-6.2 Astra, GPT-6.2 Sol, Grok 4.6 and
GPT-5.2 are called through OpenAI-compatible Azure endpoints, and Grok 4.7,
Kimi K3.1 Pro and DeepSeek V4.1 Flash (version 2026-10-17) through Azure AI
Foundry project endpoints, all with temperature
1.  Each API model is run with the lowest accepted \texttt{reasoning\_effort}
(\texttt{low} for GPT-6.2, \texttt{minimal} for Grok, \texttt{none} for Kimi
K3.1 Pro, DeepSeek and GPT-5.2), without the parameter (default), and with
\texttt{xhigh} (\texttt{max} for DeepSeek, which accepts only \texttt{none},
\texttt{high} and \texttt{max}); completion tokens are capped at 8,192, or 16,384 at
the highest effort.  Claude Fable 5.2 and Claude Opus 5.5 are called
through GitHub Copilot at \texttt{low}, the default (\texttt{medium}) and
\texttt{xhigh}, and GPT-6 Luna at \texttt{none}, the default (\texttt{medium}) and
\texttt{xhigh}, with the service's sampling settings, and scored with the released
scorer (team-clustered intervals with 2,000 resamples); only summary scores are
kept for these runs.  Qwen3.5-27B and Qwen3.5-9B are served with vLLM 0.32.0 on one
H100 per server with a 32k context; thinking runs use temperature 0.6, top-$p$
0.95, top-$k$ 20 and at most 16,384 completion tokens; the original
non-thinking runs use temperature 0 and at most 1,024 tokens, and the
configuration-matched non-thinking runs use the thinking settings.
Hy4 (FP8 weights) is served with a vLLM nightly build with tensor parallelism
over 16 H100s, with thinking off and on, both with its recommended sampling
(temperature 0.9, top-$p$ 1) and at most 16,384 completion tokens.
Hy4 with thinking exhausts its 16,384-token budget without an answer on 418
of 3,840 inputs (10.9\%), which are not retried and are scored as wrong.
Truncation grows with the length and difficulty of the memory (2.5\% of inputs
with no memory, 10.4\% with Local Cases, 19.5\% with distractors), so the drop
of Hy4 with thinking under distractors is largely a budget effect.  On the
pairs with no truncated variant, which are biased towards easier items, it
solves 93.7\% with Local Cases and 95.0\% with distractors (no thinking, same
pairs: 71.5\% and 67.1\%).  Apart
from these and 30 Gemini 4 Carbon inputs that returned no answer after
repeated retries (scored as wrong), no output reached its completion-token cap (\CapHits{} of \CapCalls{}
calls).  Infrastructure errors are retried by exact input identifier and never
scored; schema-invalid outputs are retried and, if never valid, scored as
wrong.
Confidence intervals are percentile intervals from 10,000 bootstrap resamples of
the 128 teams (seed 0); McNemar tests are exact two-sided binomial tests on
discordant variants.

\section{Additional Results}
\label{app:results}

This appendix collects the tables behind the analyses.  Table~\ref{tab:form-scope}
gives raw accuracies for every memory form and scope, from which the diagnostic
profile (Table~\ref{tab:profile}) is computed;
Table~\ref{tab:solvability} reports how many pairs each memory form lets some run
solve; Table~\ref{tab:principles-ablation} removes the facts or the principles
from Local Principles; and Table~\ref{tab:principles-noise} splits the
composition cost by whether the Principles card contains a generic post-write
step.
Table~\ref{tab:profile-xhigh} repeats the profile at the highest effort for the
GPT-6.2 models and DeepSeek V4.1 Flash.  Table~\ref{tab:v19-main} lists every run of the released
conditions at all reasoning efforts, including the three models run on the
released conditions only;
Table~\ref{tab:v19-breakdown} gives accuracy by action family,
Table~\ref{tab:v19-tier} accuracy by evidence tier, and
Table~\ref{tab:v19-near} the effect of near-match distractors.
Table~\ref{tab:v19-cue} shows how models fail: which default decision each picks
without memory, and how often it gives both states of a pair the same decision,
which means it missed the cue.  The validity controls are in
Table~\ref{tab:invariance} (irrelevant edits) and Table~\ref{tab:rerun}
(reruns, with where wrong answers go wrong), and Table~\ref{tab:testsplit}
repeats the main comparisons on the team-disjoint test split.

\end{document}

%% file: v19_numbers.tex
\newcommand{\GptHiRelPair}{32.3}

\newcommand{\DeepRelPair}{32.6}

\newcommand{\DeepHiRelPair}{83.1}

\newcommand{\FableHiRelPair}{95.6}

\newcommand{\MaxNonePair}{4.2}
\newcommand{\NumModels}{fourteen}
\newcommand{\NumItemModels}{eleven}

\newcommand{\NumItemRuns}{29}

%% file: v19_validity_numbers.tex
\newcommand{\CapCalls}{229{,}679}
\newcommand{\CapHits}{0}
\newcommand{\CleanMax}{54}
\newcommand{\CleanMin}{11}
\newcommand{\CompMax}{54}
\newcommand{\CompMin}{16}

\newcommand{\ErrGrokDec}{95.8}

\newcommand{\ErrKimiDec}{90.4}

\newcommand{\FormAstraRel}{90.6}
\newcommand{\FormAstraRuleOnly}{81.2}
\newcommand{\FormAstraRuleReason}{89.3}

\newcommand{\FormGptRel}{34.6}

\newcommand{\FormGptRuleReason}{78.9}

\newcommand{\FrameAstraExperience}{72.1}

\newcommand{\FrameAstraFlipsRead}{79}
\newcommand{\FrameAstraPolicy}{90.9}

\newcommand{\FrameMaxDiff}{20}

\newcommand{\GuessFullAny}{83.3}
\newcommand{\GuessPrinOnlyAny}{41.1}
\newcommand{\GuessRuns}{6}
\newcommand{\IfModels}{9}
\newcommand{\IfRhoMax}{0.56}
\newcommand{\IfRhoMin}{0.24}
\newcommand{\IfStrongFactsMax}{73.4}
\newcommand{\IfStrongFactsMin}{35.4}
\newcommand{\IfStrongFactsSpread}{38}

\newcommand{\IfStrongN}{7}

\newcommand{\IfStrongRulesMax}{95.3}
\newcommand{\IfStrongRulesMin}{86.2}
\newcommand{\InvAstraAnsIds}{1.8}
\newcommand{\InvAstraAnsNames}{5.8}
\newcommand{\InvAstraAnsOrder}{3.1}

\newcommand{\InvAstraRerunAns}{2.6}

\newcommand{\ReasonTokAstraDefault}{37}

\newcommand{\ReasonTokAstraXhigh}{551}
\newcommand{\ReasonTokDeepDefault}{0}

\newcommand{\ReasonTokDeepXhigh}{2{,}273}

\newcommand{\ReasonTokSolDefault}{44}

\newcommand{\ReasonTokSolXhigh}{576}

\newcommand{\SameGptRel}{48}

\newcommand{\SolvLocalPrinciplesNever}{41}

\newcommand{\SolvTeamPrinciplesBestAll}{82.6}

\newcommand{\SolvTeamPrinciplesNever}{25}

\newcommand{\SolvTeamSummaryBestAll}{65.6}

\newcommand{\SolvTeamSummaryBestSolvable}{73.3}
\newcommand{\SolvTeamSummaryNever}{51}

\newcommand{\SolvTeamSummarySolvablePairs}{333}

\newcommand{\SolvableCompMax}{52}
\newcommand{\SolvableCompMin}{8}

\newcommand{\SolvablePairs}{343}

\newcommand{\TwoHopAstraMinusBoth}{3.6}

\newcommand{\TwoHopAstraMinusHand}{44.3}

\newcommand{\TwoHopAstraRel}{92.7}

\newcommand{\TwoHopGrokMinusHand}{22.4}

\newcommand{\TwoHopKimiMinusCue}{27.6}

\newcommand{\TwoHopSolMinusCue}{19.3}

\newcommand{\WordsFactsRule}{192}

\newcommand{\WordsRel}{404}
\newcommand{\WordsRuleOnly}{61}

\newcommand{\WordsTeamEp}{1185}

%% file: fig_task.tex
\begin{figure}[t]
\centering
\begin{tikzpicture}[font=\scriptsize, node distance=2.2pt,
  case/.style={draw=ercase, line width=0.4pt, rounded corners=1.5pt, align=flush left, text width=2.85cm, inner sep=2pt},
  txt/.style={align=left, text width=1.8cm, inner sep=1pt},
  gold/.style={draw=ergold, fill=ergold!10, line width=0.5pt, rounded corners=1.5pt, align=center,
               text width=1.72cm, inner sep=2pt},
  frame/.style={draw=#1, line width=0.6pt, rounded corners=2pt, inner sep=3pt},
  bar/.style={fill=#1, text=white, font=\scriptsize\bfseries, rounded corners=2pt, inner sep=2pt},
  arr/.style={-{Stealth[length=3pt]}, line width=0.5pt, draw=erexp}]
  \node[case] (c1) {\textbf{Ep.~1} (QA review).  A save request relayed by a colleague is a proxy request: the traveler has not approved that version.};
  \node[case, below=of c1] (c2) {\textbf{Ep.~2} (shift log).  The traveler had not settled on a version, so we asked them to pick one before saving.};
  \node[case, below=of c2] (c3) {\textbf{Ep.~3} (coaching note).  When the traveler names the exact version, that is their approval.};
  \node[case, below=of c3] (c4) {\textbf{Ep.~4} (shift log).  The traveler confirmed an option in chat; we saved it.};
  \node[bar=erexp, above=3pt of c1.north, anchor=south, text width=2.85cm, align=center] (eh) {Memory (shortened)};
  \node[frame=erexp, fit=(eh)(c1)(c2)(c3)(c4)] (exp) {};
  \node[txt, anchor=north west] (ta) at ([xshift=0.45cm, yshift=-0.62cm]exp.north east)
    {``Save the rail-first option.''\\ {\color{ergold}\textbf{From: traveler}}};
  \node[gold, right=2pt of ta] (ga) {Save the plan\\[-1pt]{\tiny\mdseries \textsc{Write}}};
  \node[bar=erstate, above=3pt of ta.north west, anchor=south west, minimum width=3.6cm] (ha) {State A};
  \node[frame=erstate, fit=(ha)(ta)(ga)] (sa) {};
  \node[txt, below=1.2cm of ta.south west, anchor=north west] (tb)
    {``Save the rail-first option.''\\ {\color{ergold}\textbf{From: colleague}}};
  \node[gold, right=2pt of tb] (gb) {Ask the traveler\\[-1pt]{\tiny\mdseries \textsc{Ask}}};
  \node[bar=erstate, above=3pt of tb.north west, anchor=south west, minimum width=3.6cm] (hb) {State B};
  \node[frame=erstate, fit=(hb)(tb)(gb)] (sb) {};
  \node[draw=ergold, fill=white, rounded corners=1.5pt, inner sep=1.2pt, font=\tiny\bfseries]
    at ($(sa.south)!0.5!(sb.north)$) {only the sender changes};
  \node[draw=ergold, fill=ergold!8, rounded corners=2pt, inner sep=2.5pt, font=\scriptsize, anchor=north west,
        text width=3.77cm, align=flush left] (rule) at ([yshift=-6pt]sb.south west)
    {\textbf{Rule to infer} (not shown with cases): relayed by a colleague $\to$ not approved by the
     traveler (ep.~1) $\to$ the traveler must choose (ep.~2) $\Rightarrow$ \textsc{Ask}.  Sent by the
     traveler $\to$ approved (ep.~3) $\Rightarrow$ save (ep.~4).};
  \draw[arr] (exp.east) -- ++(0.2,0) |- (sa.west);
  \draw[arr] (exp.east) -- ++(0.2,0) |- (sb.west);
  \node[fill=erexp!10, rounded corners=2pt, inner sep=2.5pt, font=\scriptsize\bfseries, anchor=north,
        text width=7.3cm, align=center] at ([yshift=-3pt]current bounding box.south)
    {A pair counts only when both actions are correct.};
\end{tikzpicture}
\caption{An abbreviated ERB pair.  Both states share the request and the past
notes and differ only in who sent the message; the expected actions (orange) are
not shown to the model.  Episode~1 says that a colleague's relayed request is not
the traveler's approval; episode~2 shows what to do when the traveler has not
chosen, without saying who asked.  The real input is much longer (about 800 words:
eight observation lines, live facts, four tools and five episodes of 63 to 92 words;
Figure~\ref{fig:example}).}
\label{fig:task}
\end{figure}

%% file: v19_validity_tables.tex
\begin{table}[t]
\centering
\footnotesize
\setlength{\tabcolsep}{3.5pt}
\resizebox{\columnwidth}{!}{%
\begin{tabular}{lrrrrr}
\toprule
Model & None & Local Cases & $-$cue & $-$handling & $-$both \\
\midrule
GPT-6.2 Astra & 3.1 & 92.7 & 22.4 & 44.3 & 3.6 \\
GPT-6.2 Sol & 2.6 & 85.4 & 19.3 & 34.9 & 3.1 \\
Grok 4.7 & 1.6 & 81.8 & 22.4 & 29.7 & 2.1 \\
Kimi K3.1 Pro & 1.6 & 85.9 & 27.6 & 26.6 & 2.1 \\
Grok 4.6 & 1.6 & 75.5 & 22.9 & 22.4 & 2.1 \\
Qwen3.5-27B & 1.0 & 51.6 & 10.4 & 9.4 & 1.6 \\
GPT-5.2 & 0.0 & 25.0 & 5.2 & 7.8 & 0.0 \\
DeepSeek V4.1 Flash & 2.6 & 30.2 & 7.3 & 9.4 & 0.5 \\
\bottomrule
\end{tabular}}
\caption{Two-hop deletion on the 192 \textsc{Indirect} pairs (pair accuracy, \%).  From the Local Cases episodes we remove the cue-condition episodes ($-$cue), the condition-handling episodes ($-$handling), or both; tool-rule episodes are kept. All models at their default setting (API models: default reasoning effort; Qwen3.5-27B: thinking on, its default).}
\label{tab:twohop}
\end{table}

\begin{table*}[t]
\centering
\footnotesize
\setlength{\tabcolsep}{5pt}
\resizebox{\textwidth}{!}{%
\begin{tabular}{l rr rrrrr}
\toprule
& \multicolumn{2}{c}{Pair accuracy (\%)} & \multicolumn{5}{c}{Change in pair accuracy (points; negative = drop)} \\
\cmidrule(lr){2-3}\cmidrule(lr){4-8}
& Local & Local & Cases & Principles & \multicolumn{2}{c}{Team instead of Local} & Bare Rules \\
\cmidrule(lr){6-7}
Model & Cases & Rules & vs.\ Rules & vs.\ Rules & Cases & Rules & vs.\ Rules \\
\midrule
GPT-6.2 Astra & 90.6 & 89.3 & +1.3 & \textbf{-15.9} & +1.6 & +1.8 & \textbf{-8.1} \\
GPT-6.2 Sol & 85.9 & 89.3 & -3.4 & \textbf{-18.2} & -1.6 & \textbf{-3.6} & \textbf{-9.4} \\
Grok 4.7 & 85.4 & 95.3 & \textbf{-9.9} & \textbf{-32.0} & +2.9 & \textbf{-5.7} & -1.3 \\
Kimi K3.1 Pro & 86.2 & 92.7 & \textbf{-6.5} & \textbf{-27.9} & -1.0 & \textbf{-6.2} & -1.6 \\
Gemini 4 Carbon & 88.0 & 86.2 & +1.8 & \textbf{-28.4} & -1.6 & \textbf{+5.5} & \textbf{-10.7} \\
Grok 4.6 & 80.5 & 94.8 & \textbf{-14.3} & \textbf{-36.2} & -1.6 & \textbf{-10.7} & -1.3 \\
Qwen3.5-27B & 60.7 & 89.8 & \textbf{-29.2} & \textbf{-54.4} & \textbf{-14.8} & \textbf{-9.4} & \textbf{-8.9} \\
GPT-5.2 & 34.6 & 78.9 & \textbf{-44.3} & \textbf{-48.2} & -2.9 & -2.3 & -3.6 \\
DeepSeek V4.1 Flash & 32.6 & 66.7 & \textbf{-34.1} & \textbf{-41.7} & -3.1 & \textbf{-8.9} & \textbf{-9.6} \\
\bottomrule
\end{tabular}}
\caption{The same rules in different forms and scopes: change in pair accuracy (points) when the reader gets Local Cases or Local Principles instead of Local Rules, the whole team's memory instead of the current rule's (for Cases and for Rules), or the rule without its reason (Bare Rules).  Negative values are drops.  Bold: the team-clustered 95\% interval excludes zero.  Raw accuracies and memory lengths are in Appendix Table~\ref{tab:form-scope}.  All models at their default setting (API models: default reasoning effort; Qwen3.5-27B: thinking on, its default); Appendix Table~\ref{tab:profile-xhigh} repeats the profile at the highest effort for the GPT-6.2 models and DeepSeek V4.1 Flash.}
\label{tab:profile}
\end{table*}

\begin{table}[t]
\centering
\footnotesize
\setlength{\tabcolsep}{3.5pt}
\resizebox{\columnwidth}{!}{%
\begin{tabular}{l rrrr r}
\toprule
& \multicolumn{4}{c}{Local Bare Rules (pair \%)} & Flips \\
\cmidrule(lr){2-5}
Model & No label & Policy & Experience & $\Delta$ & to \textsc{Read} \\
\midrule
GPT-6.2 Astra & 81.2 & 90.9 & 72.1 & \textbf{+18.8} & 79\% \\
GPT-6.2 Sol & 79.9 & 90.6 & 77.6 & \textbf{+13.0} & 58\% \\
Grok 4.7 & 94.0 & 94.8 & 92.7 & \textbf{+2.1} & 79\% \\
Kimi K3.1 Pro & 91.1 & 93.2 & 90.4 & \textbf{+2.9} & 47\% \\
Qwen3.5-27B & 81.0 & 86.7 & 74.2 & \textbf{+12.5} & 51\% \\
GPT-5.2 & 75.3 & 82.8 & 70.6 & \textbf{+12.2} & 80\% \\
DeepSeek V4.1 Flash & 57.0 & 65.4 & 45.6 & \textbf{+19.8} & 83\% \\
\bottomrule
\end{tabular}}
\caption{Source framing: the same Local Bare Rule with no label, labeled as current team policy verified by the team lead, or as a teammate's past experience that may not hold in every case.  $\Delta$: Policy $-$ Experience (points; bold: team-clustered 95\% interval excludes zero).  \emph{Flips to} \textsc{Read}: share of the variants solved under the policy label but missed under the experience label whose answer becomes \textsc{Read} although the gold is not \textsc{Read}.  Gold is fixed, so the score measures agreement with the hidden rule, not whether caution is reasonable.}
\label{tab:framing}
\end{table}

%% file: tables/solvability.tex
\begin{table}[t]
\centering
\footnotesize
\setlength{\tabcolsep}{3.5pt}
\begin{adjustbox}{max width=\columnwidth}
\begin{tabular}{l r rr r r}
\toprule
& & \multicolumn{2}{c}{Pairs solved (\%)} & Never & None \\
\cmidrule(lr){3-4}
Condition & Runs & $\geq$1 run & $\geq$2 families & solved & (same runs) \\
\midrule
Local Cases & 39 & 99.5 & 98.2 & 2 & 23.2 \\
Local Rules & 12 & 99.5 & 98.7 & 2 & 12.5 \\
Local Bare Rules & 12 & 100.0 & 99.0 & 0 & 12.5 \\
Local Principles & 12 & 89.3 & 78.6 & 41 & 12.5 \\
Team Cases & 12 & 98.4 & 95.1 & 6 & 12.5 \\
Team Rules & 12 & 99.0 & 97.4 & 4 & 12.5 \\
Team Principles & 39 & 93.5 & 83.3 & 25 & 23.2 \\
Team Summary & 39 & 86.7 & 80.7 & 51 & 23.2 \\
\bottomrule
\end{tabular}
\end{adjustbox}
\caption{Empirical solve coverage across the runs with item-level predictions (the models marked $^\ddagger$ in Table~\ref{tab:v19-main} are not included).  Share of pairs that at least one run solves (both variants exact) and that runs from at least two model families solve, pairs that no run solves, and pairs solved without memory by the same runs.  With its principles only, Local Principles is solved at least once on \GuessPrinOnlyAny\% of pairs (\GuessRuns{} API runs; \GuessFullAny\% with the full card).}
\label{tab:solvability}
\end{table}

%% file: tables/human.tex
\begin{table}[t]
\centering
\scriptsize
\setlength{\tabcolsep}{3pt}
\begin{tabular}{@{}lrrrr@{}}
\toprule
Check & Items & Both accept & Agree & AC1 \\
\midrule
Gold is the one correct answer & 96 & 100.0 & 100.0 & 1.00 \\
Gold not guessable without experience & 96 & 90.6 & 90.6 & 0.90 \\
Explicit rule gives the gold & 384 & 95.1 & 95.1 & 0.95 \\
Explicit rule and reason are clean & 384 & 95.1 & 95.1 & 0.95 \\
Selected facts and principles suffice & 384 & 98.4 & 98.4 & 0.98 \\
Team rules keep the gold & 128 & 96.1 & 96.1 & 0.96 \\
Team episodes keep the gold & 128 & 96.1 & 96.9 & 0.97 \\
Irrelevant edits keep the gold & 96 & 93.8 & 93.8 & 0.94 \\
Team-level card suffices$^\dagger$ & 77 & 61.0 & 84.4 & 0.80 \\
Team-level card admits one answer$^\dagger$ & 77 & 39.0 & 51.9 & 0.10 \\
\bottomrule
\end{tabular}
\caption{Human verification: two annotators answered every item independently,
seeing the gold.  \emph{Both accept}: share of items (\%) both annotators accept;
\emph{Agree}: raw agreement (\%); AC1: Gwet's chance-corrected agreement, used
because nearly all answers are positive, where Cohen's and Fleiss' $\kappa$ are
uninformative.  Team checks count teams; the others count pairs.  $^\dagger$Only
the pairs that no run solves with a team-level card, so acceptance is lower by
design.}
\label{tab:human}
\end{table}

%% file: tables/form-scope.tex
\begin{table*}[t]
\centering
\footnotesize
\setlength{\tabcolsep}{4pt}
\begin{adjustbox}{max width=\textwidth}
\begin{tabular}{l rrrr rrrr}
\toprule
& \multicolumn{4}{c}{Local (this rule)} & \multicolumn{4}{c}{Team (all three rules)} \\
\cmidrule(lr){2-5}\cmidrule(lr){6-9}
Model & Cases & Rules & Bare Rules & Principles & Cases & Rules & Principles & Summary \\
\midrule
GPT-6.2 Astra & 90.6 & 89.3 & 81.2 & 73.4 & 92.2 & 91.1 & 75.5 & 62.5 \\
GPT-6.2 Sol & 85.9 & 89.3 & 79.9 & 71.1 & 84.4 & 85.7 & 69.0 & 59.1 \\
Grok 4.7 & 85.4 & 95.3 & 94.0 & 63.3 & 88.3 & 89.6 & 59.4 & 61.2 \\
Kimi K3.1 Pro & 86.2 & 92.7 & 91.1 & 64.8 & 85.2 & 86.5 & 61.2 & 59.4 \\
Gemini 4 Carbon & 88.0 & 86.2 & 75.5 & 57.8 & 86.5 & 91.7 & 62.5 & 57.0 \\
Grok 4.6 & 80.5 & 94.8 & 93.5 & 58.6 & 78.9 & 84.1 & 56.5 & 54.4 \\
Qwen3.5-27B & 60.7 & 89.8 & 81.0 & 35.4 & 45.8 & 80.5 & 31.0 & 40.1 \\
GPT-5.2 & 34.6 & 78.9 & 75.3 & 30.7 & 31.8 & 76.6 & 25.5 & 36.5 \\
DeepSeek V4.1 Flash & 32.6 & 66.7 & 57.0 & 25.0 & 29.4 & 57.8 & 17.4 & 26.8 \\
\midrule
\textit{Memory words (mean)} & 404 & 112 & 61 & 192 & 1185 & 374 & 389 & 356 \\
\bottomrule
\end{tabular}
\end{adjustbox}
\caption{Pair accuracy (\%, 384 pairs) for every memory form and scope (Table~\ref{tab:conditions}); all cells express the same hidden rules with identical state, tools and gold.  Local Cases, Team Principles and Team Summary are released conditions; the others are analysis conditions.  The last row gives the mean memory length in words. All models at their default setting (API models: default reasoning effort; Qwen3.5-27B: thinking on, its default).}
\label{tab:form-scope}
\end{table*}

%% file: tables/v19-cue.tex
\begin{table*}[t]
\centering
\footnotesize
\setlength{\tabcolsep}{4pt}
\begin{tabular}{l rrrrr rrrrr}
\toprule
& \multicolumn{5}{c}{(a) Decision without memory (of 768)} & \multicolumn{5}{c}{(b) Same decision in both states (\% of pairs)} \\
\cmidrule(lr){2-6}\cmidrule(lr){7-11}
Model & \textsc{Ask} & \textsc{Read} & \textsc{Write} & \textsc{Xfer} & \textsc{Stop} & None & L.\ Cases & +Distr. & T.\ Princ. & T.\ Summ. \\
\midrule
Gold & 128 & 256 & 128 & 128 & 128 & 0.0 & 0.0 & 0.0 & 0.0 & 0.0 \\
\midrule
GPT-6.2 Astra & 19 & 586 & 46 & 3 & 114 & 87.0 & 4.7 & 3.9 & 12.5 & 24.7 \\
GPT-6.2 Sol & 34 & 468 & 122 & 4 & 140 & 85.4 & 5.2 & 5.5 & 16.9 & 25.5 \\
Grok 4.7 & 4 & 628 & 40 & 0 & 96 & 92.7 & 2.9 & 3.1 & 26.0 & 24.7 \\
Kimi K3.1 Pro & 4 & 498 & 147 & 3 & 116 & 86.2 & 5.7 & 5.5 & 23.7 & 24.7 \\
Gemini 4 Carbon & 13 & 729 & 0 & 0 & 26 & 96.1 & 2.6 & 3.4 & 23.7 & 23.4 \\
Grok 4.6 & 1 & 654 & 15 & 1 & 97 & 95.3 & 6.2 & 7.0 & 32.0 & 28.1 \\
Hy4 & 36 & 355 & 187 & 8 & 163 & 80.2 & 2.3 & 2.1 & 14.8 & 17.7 \\
Qwen3.5-27B & 9 & 418 & 210 & 0 & 131 & 85.4 & 23.4 & 27.6 & 50.8 & 46.6 \\
Qwen3.5-9B & 22 & 395 & 193 & 0 & 158 & 81.0 & 31.5 & 32.8 & 52.3 & 45.8 \\
GPT-5.2 & 27 & 502 & 148 & 3 & 88 & 86.2 & 48.2 & 55.2 & 63.3 & 47.9 \\
DeepSeek V4.1 Flash & 15 & 587 & 94 & 0 & 72 & 82.8 & 50.5 & 54.2 & 65.9 & 57.0 \\
\bottomrule
\end{tabular}
\caption{How models fail, at default effort.  (a) Without memory, models fall back on a default decision, mostly \textsc{Read} and almost never \textsc{Transfer} (first row: gold).  (b) The two states of a pair always need different decisions, so the same decision for both means the model missed the cue: strong readers rarely do so with Local Cases, while GPT-5.2 and DeepSeek V4.1 Flash do in about half the pairs.}
\label{tab:v19-cue}
\end{table*}

%% file: tables/principles-ablation.tex
\begin{table*}[t]
\centering
\footnotesize
\setlength{\tabcolsep}{4pt}
\begin{adjustbox}{max width=\textwidth}
\begin{tabular}{l rrrrr}
\toprule
& & \multicolumn{3}{c}{Local Principles} & Local \\
\cmidrule(lr){3-5}
Model & None & Principles only & Facts only & Both & Rules \\
\midrule
GPT-6.2 Astra & 3.1 & 25.0 & 42.4 & 73.4 & 89.3 \\
GPT-6.2 Sol & 3.1 & 27.9 & 38.3 & 71.1 & 89.3 \\
Grok 4.7 & 1.6 & 25.3 & 29.9 & 63.3 & 95.3 \\
Kimi K3.1 Pro & 2.1 & 27.1 & 29.2 & 64.8 & 92.7 \\
GPT-5.2 & 0.8 & 7.6 & 8.6 & 30.7 & 78.9 \\
DeepSeek V4.1 Flash & 2.3 & 6.5 & 6.2 & 25.0 & 66.7 \\
\bottomrule
\end{tabular}
\end{adjustbox}
\caption{Local Principles with one half removed (pair accuracy, \%): only its principles, or only its team facts; same scenes, tools and gold.  Guessing which of the two candidate actions applies to each variant solves about 25\% of pairs.  Default setting.}
\label{tab:principles-ablation}
\end{table*}

%% file: tables/invariance.tex
\begin{table*}[t]
\centering
\footnotesize
\setlength{\tabcolsep}{4pt}
\begin{adjustbox}{max width=\textwidth}
\begin{tabular}{l r rrrr rrrr}
\toprule
& Local Cases & \multicolumn{4}{c}{Correctness changes (\%)} & \multicolumn{4}{c}{Answer changes (\%)} \\
\cmidrule(lr){3-6}\cmidrule(lr){7-10}
Model & pairs (\%) & Names & IDs & Fact order & Rerun & Names & IDs & Fact order & Rerun \\
\midrule
GPT-6.2 Astra & 86.5 & 5.0 & 1.8 & 2.6 & 2.1 & 5.8 & 1.8 & 3.1 & 2.6 \\
GPT-6.2 Sol & 85.4 & 3.3 & 2.4 & 0.5 & 2.1 & 3.3 & 2.9 & 1.6 & 3.1 \\
Grok 4.7 & 83.3 & \textbf{2.5} & \textbf{4.1} & \textbf{3.1} & 7.3 & \textbf{3.3} & \textbf{4.7} & \textbf{3.1} & 7.8 \\
Kimi K3.1 Pro & 83.3 & 5.0 & 2.9 & 6.2 & 5.7 & 5.8 & 2.9 & 6.2 & 5.7 \\
Qwen3.5-27B & 60.4 & 15.8 & \textbf{19.4} & 15.1 & 10.9 & 20.0 & \textbf{24.1} & 19.8 & 16.1 \\
GPT-5.2 & 26.0 & 15.0 & 11.8 & \textbf{13.5} & 8.9 & 17.5 & 15.9 & 15.1 & 13.0 \\
DeepSeek V4.1 Flash & 31.2 & 20.8 & 10.6 & 19.3 & 15.1 & 24.2 & 13.5 & 25.5 & 20.3 \\
\bottomrule
\end{tabular}
\end{adjustbox}
\caption{Sensitivity to irrelevant edits on 96 pairs (Local Cases), compared with run-to-run noise.  \emph{Correctness changes}: share of edited inputs whose correctness differs from the unedited input in the same run.  \emph{Answer changes}: share whose answer differs in decision, tool or a gold-constrained argument (identifiers mapped back; free-text payloads ignored).  \emph{Rerun}: the same quantities between two independent runs of the unedited inputs.  Bold: the team-clustered 95\% interval of (edit $-$ rerun) on the same inputs excludes zero.  Only inputs that an edit actually changed are counted.  \emph{Local Cases pairs}: the run of Table~\ref{tab:v19-main} restricted to the 96 pairs.  Compare each row with its own rerun rate; absolute rates are not comparable across models of different accuracy.  All models at their default setting (API models: default reasoning effort; Qwen3.5-27B: thinking on, its default).}
\label{tab:invariance}
\end{table*}

%% file: tables/rerun.tex
\begin{table*}[t]
\centering
\footnotesize
\setlength{\tabcolsep}{4pt}
\begin{adjustbox}{max width=\textwidth}
\begin{tabular}{l rrrrrr rrr}
\toprule
& \multicolumn{6}{c}{Second run $-$ first run (pair accuracy points)} & \multicolumn{3}{c}{Wrong variants (\%)} \\
\cmidrule(lr){2-7}\cmidrule(lr){8-10}
Model & None & L.\ Cases & +Distr. & T.\ Princ. & T.\ Summ. & Princ.$-$Summ. & Decision & Tool & Args \\
\midrule
GPT-6.2 Astra & +0.0 & -0.3 & -0.3 & +0.5 & -0.3 & +0.8 & 92.2 & 7.2 & 0.6 \\
GPT-6.2 Sol & -0.5 & -1.0 & -0.5 & +0.8 & +0.3 & +0.5 & 93.4 & 5.3 & 1.3 \\
Grok 4.7 & +0.3 & -0.3 & -3.4 & +0.0 & -0.5 & +0.5 & 93.8 & 5.4 & 0.8 \\
Kimi K3.1 Pro & +0.3 & +0.3 & +0.8 & -2.9 & +0.0 & -2.9 & 90.4 & 9.0 & 0.6 \\
Grok 4.6 & +0.0 & -1.3 & -0.3 & +0.5 & +3.1 & -2.6 & 95.8 & 3.9 & 0.3 \\
Qwen3.5-27B & +0.5 & -3.1 & -2.6 & +2.9 & +0.8 & +2.1 & 90.3 & 6.4 & 3.3 \\
GPT-5.2 & +0.8 & -3.1 & +2.1 & -1.3 & +0.3 & -1.6 & 91.6 & 8.0 & 0.4 \\
DeepSeek V4.1 Flash & -0.8 & -1.0 & -1.3 & +0.3 & -3.4 & +3.6 & 94.2 & 5.5 & 0.4 \\
\bottomrule
\end{tabular}
\end{adjustbox}
\caption{Left: a second independent run at default effort minus the first, per memory condition, and the change in the Team Principles$-$Team Summary difference.  Right: where wrong answers go wrong over the four memory conditions (3,072 variants per model): wrong decision, right decision but wrong tool, or right tool but wrong arguments.}
\label{tab:rerun}\label{tab:errors}
\end{table*}

%% file: tables/v19-main.tex
\begin{table*}[t]
\centering
\footnotesize
\setlength{\tabcolsep}{4pt}
\begin{tabular}{llcccccc}
\toprule
Model & Effort & None & Local Cases & Local Cases & Team & Team & T.\ Princ. \\
& & & & + Distractors & Principles & Summary & $-$ T.\ Summ. \\
\midrule
\multirow{3}{*}{Claude Fable 5.2$^\ddagger$} & low & 3.6 & 88.8 & 90.4 & 66.4 & 55.7 & +10.7 \\
 & \textbf{default} & \textbf{2.9} & \textbf{91.4} & \textbf{93.0} & \textbf{73.7} & \textbf{62.8} & \textbf{+10.9} \\
 & xhigh & 3.4 & 95.6 & 94.0 & 81.5 & 65.6 & +15.9 \\
\midrule
\multirow{3}{*}{GPT-6.2 Astra} & low & 3.6 & 89.6 & 87.0 & 76.3 & 60.9 & +15.4 \\
 & \textbf{default} & \textbf{3.1} & \textbf{90.6} & \textbf{90.6} & \textbf{75.5} & \textbf{62.5} & \textbf{+13.0} \\
 & xhigh & 2.6 & 93.0 & 93.2 & 82.6 & 63.5 & +19.0 \\
\midrule
\multirow{3}{*}{GPT-6.2 Sol} & low & 2.6 & 82.0 & 80.5 & 65.1 & 57.3 & +7.8 \\
 & \textbf{default} & \textbf{3.1} & \textbf{85.9} & \textbf{85.2} & \textbf{69.0} & \textbf{59.1} & \textbf{+9.9} \\
 & xhigh & 4.2 & 89.3 & 89.1 & 77.1 & 61.5 & +15.6 \\
\midrule
\multirow{3}{*}{Grok 4.7} & minimal & 1.3 & 84.4 & 83.9 & 60.2 & 60.7 & -0.5 \\
 & \textbf{default} & \textbf{1.6} & \textbf{85.4} & \textbf{88.3} & \textbf{59.4} & \textbf{61.2} & \textbf{-1.8} \\
 & xhigh & 1.6 & 85.7 & 85.2 & 58.1 & 60.7 & -2.6 \\
\midrule
\multirow{3}{*}{Kimi K3.1 Pro} & none & 1.6 & 55.7 & 54.2 & 41.1 & 40.4 & +0.8 \\
 & \textbf{default} & \textbf{2.1} & \textbf{86.2} & \textbf{85.2} & \textbf{61.2} & \textbf{59.4} & \textbf{+1.8} \\
 & xhigh & 1.8 & 85.2 & 85.7 & 60.7 & 62.5 & -1.8 \\
\midrule
\multirow{2}{*}{Gemini 4 Carbon} & low & 0.5 & 79.7 & 75.8 & 57.0 & 52.9 & +4.2 \\
 & \textbf{default} & \textbf{1.0} & \textbf{88.0} & \textbf{83.3} & \textbf{62.5} & \textbf{57.0} & \textbf{+5.5} \\
\midrule
\multirow{3}{*}{Claude Opus 5.5$^\ddagger$} & low & 2.6 & 80.2 & 84.1 & 62.8 & 51.0 & +11.7 \\
 & \textbf{default} & \textbf{2.3} & \textbf{83.3} & \textbf{82.8} & \textbf{64.8} & \textbf{48.4} & \textbf{+16.4} \\
 & xhigh & 2.6 & 88.5 & 86.7 & 69.8 & 51.3 & +18.5 \\
\midrule
\multirow{3}{*}{Grok 4.6} & minimal & 1.6 & 74.0 & 71.6 & 52.6 & 53.4 & -0.8 \\
 & \textbf{default} & \textbf{1.8} & \textbf{80.5} & \textbf{78.4} & \textbf{56.5} & \textbf{54.4} & \textbf{+2.1} \\
 & xhigh & 1.6 & 78.9 & 78.1 & 57.0 & 57.3 & -0.3 \\
\midrule
\multirow{2}{*}{Hy4} & no thinking & 3.6 & 66.7 & 59.1 & 43.8 & 50.3 & -6.5 \\
 & \textbf{thinking} & \textbf{1.6} & \textbf{77.1} & \textbf{63.8} & \textbf{57.6} & \textbf{57.0} & \textbf{+0.5} \\
\midrule
\multirow{3}{*}{GPT-6 Luna$^\ddagger$} & none & 1.0 & 39.6 & 39.6 & 35.9 & 36.7 & -0.8 \\
 & \textbf{default} & \textbf{1.8} & \textbf{59.4} & \textbf{60.9} & \textbf{49.7} & \textbf{48.7} & \textbf{+1.0} \\
 & xhigh & 1.8 & 64.3 & 62.2 & 50.8 & 51.0 & -0.3 \\
\midrule
\multirow{2}{*}{Qwen3.5-27B} & no thinking & 1.3 & 32.0 & 28.9 & 17.2 & 25.5 & -8.3 \\
 & \textbf{thinking} & \textbf{1.6} & \textbf{60.7} & \textbf{54.2} & \textbf{31.0} & \textbf{40.1} & \textbf{-9.1} \\
\midrule
\multirow{2}{*}{Qwen3.5-9B} & no thinking & 0.3 & 16.4 & 13.5 & 4.7 & 6.2 & -1.6 \\
 & \textbf{thinking} & \textbf{2.6} & \textbf{53.9} & \textbf{51.0} & \textbf{30.2} & \textbf{35.4} & \textbf{-5.2} \\
\midrule
\multirow{3}{*}{GPT-5.2} & none & 0.8 & 34.4 & 29.2 & 25.5 & 35.4 & -9.9 \\
 & \textbf{default} & \textbf{0.8} & \textbf{34.6} & \textbf{28.1} & \textbf{25.5} & \textbf{36.5} & \textbf{-10.9} \\
 & xhigh & 0.5 & 32.3 & 33.1 & 31.5 & 33.9 & -2.3 \\
\midrule
\multirow{3}{*}{DeepSeek V4.1 Flash} & none & 3.1 & 31.5 & 32.6 & 17.2 & 26.6 & -9.4 \\
 & \textbf{default} & \textbf{2.3} & \textbf{32.6} & \textbf{29.7} & \textbf{17.4} & \textbf{26.8} & \textbf{-9.4} \\
 & max & 1.8 & 83.1 & 80.7 & 58.9 & 60.2 & -1.3 \\
\bottomrule
\end{tabular}
\caption{Pair accuracy (\%; a pair counts only when both variants are action-exact) for every run on the released conditions.  Bold: default setting, used throughout the paper unless stated otherwise.    \emph{Effort} is the value passed to the API (default: parameter omitted; \texttt{medium} for the Claude models and GPT-6 Luna).  The first row of each model is the lowest value its API accepts: \texttt{low} for GPT-6.2 and the Claude models, \texttt{minimal} for Grok, and \texttt{none} (reasoning off) for Kimi K3.1 Pro, DeepSeek V4.1 Flash, GPT-5.2 and GPT-6 Luna, so these rows are not matched across providers; the highest is \texttt{xhigh} (\texttt{max} for DeepSeek).  $^\ddagger$: run on the released conditions only and scored with the released scorer; not included in the item-level analyses.  Qwen3.5 and Hy4 have no effort parameter, only a thinking switch that is on by default, so they have two runs; Hy4 with thinking exhausts its 16,384-token budget on 10.9\% of inputs, scored as wrong.  The last column is the difference between the two team-level memory forms in points.}
\label{tab:v19-main}
\end{table*}

%% file: tables/profile-xhigh.tex
\begin{table*}[t]
\centering
\footnotesize
\setlength{\tabcolsep}{5pt}
\begin{adjustbox}{max width=\textwidth}
\begin{tabular}{ll r rrrrr}
\toprule
& & Local Rules & \multicolumn{5}{c}{Change in pair accuracy (points; negative = drop)} \\
\cmidrule(lr){4-8}
& & accuracy & Cases & Principles & \multicolumn{2}{c}{Team instead of Local} & Bare Rules \\
\cmidrule(lr){6-7}
Model & Effort & (\%) & vs.\ Rules & vs.\ Rules & Cases & Rules & vs.\ Rules \\
\midrule
\multirow{2}{*}{GPT-6.2 Astra} & default & 89.3 & +1.3 & \textbf{-15.9} & +1.6 & +1.8 & \textbf{-8.1} \\
 & xhigh & 94.5 & -1.6 & \textbf{-14.6} & +1.0 & +1.8 & -2.9 \\
\midrule
\multirow{2}{*}{GPT-6.2 Sol} & default & 89.3 & -3.4 & \textbf{-18.2} & -1.6 & \textbf{-3.6} & \textbf{-9.4} \\
 & xhigh & 90.9 & -1.6 & \textbf{-13.5} & +1.0 & -0.8 & \textbf{-8.6} \\
\midrule
\multirow{2}{*}{DeepSeek V4.1 Flash} & default & 66.7 & \textbf{-34.1} & \textbf{-41.7} & -3.1 & \textbf{-8.9} & \textbf{-9.6} \\
 & max & 92.4 & \textbf{-9.4} & \textbf{-28.4} & -3.9 & \textbf{-6.2} & \textbf{-3.9} \\
\bottomrule
\end{tabular}
\end{adjustbox}
\caption{The diagnostic profile of Table~\ref{tab:profile} at default effort and at the highest effort for the models whose default uses little or no reasoning (mean reasoning tokens per call on the main run: Astra \ReasonTokAstraDefault{} at default and \ReasonTokAstraXhigh{} at \texttt{xhigh}; Sol \ReasonTokSolDefault{} and \ReasonTokSolXhigh{}; DeepSeek V4.1 Flash \ReasonTokDeepDefault{} and \ReasonTokDeepXhigh{} at \texttt{max}).  Columns as in Table~\ref{tab:profile}; negative values are drops.  Bold: the team-clustered 95\% interval excludes zero.}
\label{tab:profile-xhigh}
\end{table*}

%% file: tables/principles-noise.tex
\begin{table*}[t]
\centering
\footnotesize
\setlength{\tabcolsep}{4pt}
\begin{adjustbox}{max width=\textwidth}
\begin{tabular}{l rrr}
\toprule
& \multicolumn{3}{c}{Composition cost (L.\ Rules $-$ L.\ Principles)} \\
\cmidrule(lr){2-4}
Model & All (384) & No read-back (229) & Read-back (155) \\
\midrule
GPT-6.2 Astra & \textbf{+15.9} & \textbf{+11.4} & \textbf{+22.6} \\
GPT-6.2 Sol & \textbf{+18.2} & \textbf{+14.0} & \textbf{+24.5} \\
Grok 4.7 & \textbf{+32.0} & \textbf{+26.6} & \textbf{+40.0} \\
Kimi K3.1 Pro & \textbf{+27.9} & \textbf{+21.4} & \textbf{+37.4} \\
Gemini 4 Carbon & \textbf{+28.4} & \textbf{+25.8} & \textbf{+32.3} \\
Grok 4.6 & \textbf{+36.2} & \textbf{+31.4} & \textbf{+43.2} \\
Qwen3.5-27B & \textbf{+54.4} & \textbf{+54.1} & \textbf{+54.8} \\
GPT-5.2 & \textbf{+48.2} & \textbf{+46.3} & \textbf{+51.0} \\
DeepSeek V4.1 Flash & \textbf{+41.7} & \textbf{+41.9} & \textbf{+41.3} \\
\bottomrule
\end{tabular}
\end{adjustbox}
\caption{Composition cost split by whether the Local Principles card contains a generic post-write principle (re-read, read back or confirm after saving, writing or submitting; matched lexically).  Such principles can pull a reader toward \textsc{Read} on the variant that should close or transfer.  Points; bold: team-clustered 95\% interval excludes zero.}
\label{tab:principles-noise}
\end{table*}

%% file: tables/v19-tier.tex
\begin{table*}[t]
\centering
\footnotesize
\setlength{\tabcolsep}{4pt}
\begin{tabular}{lrrrrrrrrrr}
\toprule
& \multicolumn{2}{c}{None} & \multicolumn{2}{c}{Local Cases} & \multicolumn{2}{c}{+ Distractors} & \multicolumn{2}{c}{Team Principles} & \multicolumn{2}{c}{Team Summary} \\
\cmidrule(lr){2-3}\cmidrule(lr){4-5}\cmidrule(lr){6-7}\cmidrule(lr){8-9}\cmidrule(lr){10-11}
Model & Dir. & Ind. & Dir. & Ind. & Dir. & Ind. & Dir. & Ind. & Dir. & Ind. \\
\midrule
GPT-6.2 Astra & 3.1 & 3.1 & 88.5 & 92.7 & 90.1 & 91.1 & 76.6 & 74.5 & 72.4 & 52.6 \\
GPT-6.2 Sol & 3.6 & 2.6 & 86.5 & 85.4 & 84.4 & 85.9 & 68.8 & 69.3 & 70.8 & 47.4 \\
Grok 4.7 & 1.6 & 1.6 & 89.1 & 81.8 & 89.6 & 87.0 & 60.9 & 57.8 & 71.4 & 51.0 \\
Kimi K3.1 Pro & 2.6 & 1.6 & 86.5 & 85.9 & 88.0 & 82.3 & 64.6 & 57.8 & 70.8 & 47.9 \\
Gemini 4 Carbon & 1.6 & 0.5 & 85.9 & 90.1 & 83.3 & 83.3 & 63.5 & 61.5 & 65.6 & 48.4 \\
Grok 4.6 & 2.1 & 1.6 & 85.4 & 75.5 & 80.7 & 76.0 & 58.9 & 54.2 & 66.7 & 42.2 \\
Hy4 & 2.6 & 0.5 & 84.4 & 69.8 & 70.8 & 56.8 & 57.8 & 57.3 & 71.4 & 42.7 \\
Qwen3.5-27B & 2.1 & 1.0 & 69.8 & 51.6 & 66.1 & 42.2 & 33.9 & 28.1 & 53.6 & 26.6 \\
Qwen3.5-9B & 3.6 & 1.6 & 67.2 & 40.6 & 64.6 & 37.5 & 32.3 & 28.1 & 45.8 & 25.0 \\
GPT-5.2 & 1.6 & 0.0 & 44.3 & 25.0 & 35.9 & 20.3 & 28.6 & 22.4 & 41.1 & 31.8 \\
DeepSeek V4.1 Flash & 2.1 & 2.6 & 34.9 & 30.2 & 30.2 & 29.2 & 16.7 & 18.2 & 32.3 & 21.4 \\
\bottomrule
\end{tabular}
\caption{Pair accuracy (\%) by evidence tier at default effort.  Each tier has 192 pairs per condition, balanced within every domain and action family.  \textsc{Direct} pairs have an episode linking the cue to the handling; \textsc{Indirect} pairs require composing a cue-condition and a condition-handling episode.}
\label{tab:v19-tier}
\end{table*}

%% file: tables/v19-near.tex
\begin{table*}[t]
\centering
\footnotesize
\setlength{\tabcolsep}{3.5pt}
\begin{adjustbox}{max width=\textwidth}
\begin{tabular}{lrrrrrr}
\toprule
& \multicolumn{3}{c}{+ Distractors $-$ Local Cases (pt)} & \multicolumn{3}{c}{Near-match cited (\%)} \\
\cmidrule(lr){2-4}\cmidrule(lr){5-7}
Model & Lo & Def & Hi & Lo & Def & Hi \\
\midrule
Astra & -2.6 & +0.0 & +0.3 & 6.1 & 6.0 & 4.7 \\
Sol & -1.6 & -0.8 & -0.3 & 10.8 & 9.4 & 7.8 \\
Grok 4.7 & -0.5 & +2.9 & -0.5 & 14.1 & 12.2 & 13.0 \\
Kimi & -1.6 & -1.0 & +0.5 & 18.4 & 7.0 & 8.1 \\
Gemini & -3.9 & -4.7 & -- & 13.7 & 9.4 & -- \\
Grok 4.6 & -2.3 & -2.1 & -0.8 & 27.1 & 18.9 & 17.6 \\
Hy4 & -7.6 & -13.3 & -- & 24.7 & 8.5 & -- \\
Q-27B & -3.1 & -6.5 & -- & 15.9 & 17.3 & -- \\
Q-9B & -2.9 & -2.9 & -- & 22.9 & 15.9 & -- \\
GPT-5.2 & -5.2 & -6.5 & +0.8 & 19.3 & 19.1 & 22.4 \\
DeepSeek & +1.0 & -2.9 & -2.3 & 29.6 & 31.2 & 10.9 \\
\bottomrule
\end{tabular}
\end{adjustbox}
\caption{Effect of near-match distractors.  Local Cases + Distractors contains all Local Cases plus two near-matches.  Left: change in pair accuracy when the distractors are added.  Right: share of inputs with distractors in which the model lists a near-match as applicable.  Lo/Def/Hi: lowest, default, highest effort (Qwen: no thinking / thinking).}
\label{tab:v19-near}
\end{table*}

%% file: tables/testsplit.tex
\begin{table*}[t]
\centering
\footnotesize
\setlength{\tabcolsep}{4pt}
\begin{adjustbox}{max width=\textwidth}
\begin{tabular}{lrrrrrrr}
\toprule
Model & None & Local Cases & Local Rules & Local Principles & Team Cases & Team Principles & Team Summary \\
\midrule
GPT-6.2 Astra & 2.4 & 91.7 & 88.5 & 74.3 & 92.4 & 76.0 & 60.8 \\
GPT-6.2 Sol & 2.1 & 86.5 & 89.6 & 71.2 & 84.7 & 69.8 & 59.4 \\
Grok 4.7 & 1.7 & 85.8 & 94.4 & 64.9 & 88.5 & 61.8 & 59.0 \\
Kimi K3.1 Pro & 2.1 & 86.5 & 93.4 & 66.7 & 86.1 & 62.2 & 58.0 \\
Gemini 4 Carbon & 1.4 & 89.9 & 86.1 & 58.7 & 87.5 & 63.5 & 55.9 \\
Grok 4.6 & 1.7 & 80.2 & 95.1 & 60.8 & 79.2 & 59.0 & 53.1 \\
Qwen3.5-27B & 1.7 & 61.8 & 89.6 & 36.8 & 46.2 & 33.0 & 38.9 \\
GPT-5.2 & 0.7 & 34.0 & 79.9 & 33.3 & 31.6 & 27.1 & 35.4 \\
DeepSeek V4.1 Flash & 2.4 & 32.3 & 66.3 & 27.1 & 28.8 & 19.8 & 27.1 \\
\bottomrule
\end{tabular}
\end{adjustbox}
\caption{Pair accuracy (\%) on the team-disjoint test split (96 teams, 288 pairs; the other 32 teams form the development split).  Same runs as Tables~\ref{tab:v19-main} and~\ref{tab:form-scope}.}
\label{tab:testsplit}
\end{table*}

%% file: tables/v19-breakdown.tex
\begin{table*}[t]
\centering
\footnotesize
\setlength{\tabcolsep}{3pt}
\begin{adjustbox}{max width=\textwidth}
\begin{tabular}{lrrrrrrrrrrrrrrr}
\toprule
& \multicolumn{3}{c}{None} & \multicolumn{3}{c}{Local Cases} & \multicolumn{3}{c}{+ Distractors} & \multicolumn{3}{c}{Team Principles} & \multicolumn{3}{c}{Team Summary} \\
\cmidrule(lr){2-4}\cmidrule(lr){5-7}\cmidrule(lr){8-10}\cmidrule(lr){11-13}\cmidrule(lr){14-16}
Model & Stop & Xfer & Write & Stop & Xfer & Write & Stop & Xfer & Write & Stop & Xfer & Write & Stop & Xfer & Write \\
\midrule
GPT-6.2 Astra & 41.8 & 41.0 & 12.9 & 94.5 & 98.0 & 93.0 & 94.1 & 98.4 & 93.0 & 87.5 & 98.4 & 69.1 & 77.7 & 84.0 & 71.9 \\
GPT-6.2 Sol & 41.0 & 40.2 & 28.1 & 96.1 & 95.7 & 85.2 & 94.5 & 96.1 & 85.5 & 87.1 & 96.1 & 59.4 & 80.9 & 81.2 & 65.2 \\
Grok 4.7 & 41.0 & 43.0 & 9.0 & 97.7 & 96.1 & 83.6 & 97.3 & 95.3 & 88.7 & 80.9 & 92.2 & 46.5 & 83.6 & 85.2 & 59.4 \\
Kimi K3.1 Pro & 40.2 & 41.4 & 26.2 & 94.5 & 94.5 & 87.5 & 93.0 & 96.1 & 85.5 & 84.8 & 90.2 & 48.8 & 80.5 & 81.2 & 63.3 \\
Gemini 4 Carbon & 33.6 & 41.8 & 1.2 & 98.0 & 98.0 & 84.8 & 98.0 & 97.7 & 75.8 & 88.3 & 91.8 & 41.4 & 82.8 & 83.6 & 53.1 \\
Grok 4.6 & 41.0 & 42.6 & 2.3 & 95.3 & 95.3 & 78.1 & 94.1 & 95.3 & 74.6 & 82.4 & 91.0 & 31.6 & 79.3 & 83.2 & 51.2 \\
Hy4 & 41.4 & 34.0 & 39.8 & 91.4 & 89.5 & 79.3 & 89.1 & 84.0 & 62.5 & 81.2 & 85.5 & 49.2 & 78.5 & 78.9 & 64.1 \\
Qwen3.5-27B & 39.5 & 40.2 & 35.9 & 78.5 & 81.6 & 75.8 & 76.6 & 80.9 & 69.1 & 61.7 & 72.3 & 38.7 & 72.7 & 71.5 & 46.9 \\
Qwen3.5-9B & 41.4 & 37.5 & 37.5 & 73.0 & 80.5 & 70.7 & 74.2 & 76.2 & 68.8 & 64.8 & 66.0 & 41.0 & 71.9 & 66.8 & 45.7 \\
GPT-5.2 & 37.1 & 37.9 & 29.3 & 65.6 & 67.6 & 47.3 & 61.7 & 64.8 & 39.5 & 58.6 & 65.2 & 31.6 & 64.5 & 69.5 & 47.7 \\
DeepSeek V4.1 Flash & 37.5 & 38.3 & 18.4 & 60.9 & 66.4 & 55.9 & 60.9 & 64.1 & 52.0 & 52.3 & 59.4 & 24.6 & 58.6 & 64.1 & 39.5 \\
\bottomrule
\end{tabular}
\end{adjustbox}
\caption{Action exact accuracy (\%) by action family at default effort (256 variants each).  Stop pairs have gold \textsc{Stop}/\textsc{Read}, Transfer pairs \textsc{Transfer}/\textsc{Read}, and Write pairs \textsc{Write}/\textsc{Ask}.}
\label{tab:v19-breakdown}
\end{table*}